\documentclass[11pt]{article}

\usepackage[margin=1in]{geometry}
\usepackage[T1]{fontenc}
\usepackage{authblk}
\usepackage{amsmath,amssymb,amsthm,mathtools}
\usepackage{microtype}
\usepackage[inline]{enumitem}
\usepackage{graphicx}
\usepackage[algo2e,ruled]{algorithm2e}
\usepackage{amartya_ltx}
\usetikzlibrary{arrows.meta}
\usepackage{thm-restate}
\usepackage[numbers,sort&compress]{natbib}
\usepackage[colorlinks=true,linkcolor=blue,citecolor=blue,urlcolor=cyan]{hyperref}
\usepackage[nameinlink,noabbrev]{cleveref}

\newtheorem{theorem}{Theorem}
\newtheorem{lemma}{Lemma}
\newtheorem{proposition}{Proposition}
\newtheorem{corollary}{Corollary}
\theoremstyle{definition}
\newtheorem{definition}{Definition}
\theoremstyle{remark}
\newtheorem{remark}{Remark}

\let\figureref\Cref

\title{The Sample Complexity of Private PAC Learning}
\author[1]{Prathamesh Dharangutte}
\author[1]{Amartya Sanyal}
\affil[1]{Department of Computer Science, University of Copenhagen}
\affil[ ]{\texttt{\{prathamesh.dharangutte, amsa\}@di.ku.dk}}
\date{}
\makeatletter
\hypersetup{pdftitle={\@title},pdfauthor={Prathamesh Dharangutte and Amartya Sanyal}}
\makeatother

\begin{document}
\maketitle

\begin{abstract}
  We propose stable radius a new combinatorial measure for hypothesis
  classes that exactly characterises the sample complexity of
  approximate differentially private PAC learning. This resolves an
  open question asked in several prior works including \citet{NissimStemmerTsfadia2026}.
\end{abstract}

\section{Introduction}
\label{sec:intro}

Private PAC learning requires a learner to output a hypothesis with
a small population error while protecting the privacy of each individual
training example~\citep{KasiviswanathanEtAl2011}. Differential
privacy~(DP)~\citep{DworkEtAl2006} formalises this condition by
guaranteeing that the learner's output distribution does not change
much when one training example is replaced. However, learning with DP
can require substantially more examples than non-private learning.
Without privacy, the sample complexity of realisable binary
classification for a hypothesis class $\cH$ is of order $\VC\br{\cH}$~\citep{BlumerEtAl1989}. Under
approximate differential privacy, \citet{AlonEtAl2022} showed that a
class is learnable if and only if its Littlestone dimension is finite. While this settled the qualitative
question of which classes are privately learnable, a quantitative
characterisation of the sample complexity has remained open.Throughout, we assume that the instance domain $\cX$ is finite, unless
stated otherwise. The results can be extended to infinite domain under
suitable measurability assumptions~(see~\Cref{remark:measure}).

\begin{definition}[Differentially private PAC learning]
    \label{def:dp-pac}
    Let $\cH\subseteq\bc{0,1}^{\cX}$ be a hypothesis class. A
    (possibly improper) learner $\learner$ taking $n$ labelled
    examples is $(\alpha,\beta)$-PAC for $\cH$ if, for every
    $\cH$-realisable distribution $P$ on $\cX\times\bc{0,1}$,
    \[
        \Pr_{S\sim P^n}\bs{\err_P(\learner(S))\leq\alpha}\geq 1-\beta,
    \]
    where $\err_P(h)=\Pr_{(x,y)\sim P}\bs{h(x)\ne y}$. Further,
    $\learner$ is $(\epsilon,\delta)$-DP if, for all neighbouring samples $T,T'$ of size $n$ that differ in one example and every measurable output
    $E$,
    \[
        \Pr\bs{\learner(T)\in E}\leq e^\epsilon\Pr\bs{\learner(T')\in E}+\delta.
    \]
\end{definition}

\noindent For simplicity, we set $\epsilon=1$, $\beta=1/4$ and
$\delta=n^{-2}$, unless stated otherwise.
\citet{AlonEtAl2022} showed that learning a class of Littlestone
dimension $D=\ldim\br{\cH}$ requires $n=\Om{\logstar D}$ examples,
where $\logstar$ is the iterated logarithm. Together with the
non-private VC lower bound, this gives
$n=\Om{v+\logstar D}$, where \(v=\VC\br{\cH}\). Throughout we take $\logstar$ and the logarithms of $v, D$ and $\logstar D$ to be at least one. On the other hand,
\citet{moran2026} proved a $O_\alpha\br{D\log D}$ upper bound on the number of required examples in the same privacy regime. This left open a vast gap between the \(\logstar D\) lower bound and \(D\log D\) upper bound on the sample complexity of private PAC learning. In their COLT open problem, \citet{NissimStemmerTsfadia2026} asked for a combinatorial
characterisation of private sample complexity, starting with
whether $\poly{v,\logstar D}$ examples suffice for every class.

Recent work has shown both that $\br{v,D}$ does not determine the private
sample complexity of a class and that the conjectured polynomial
bound fails. First, \citet{DharangutteSanyal2026} showed two classes with VC dimension \(v\) and Littlestone dimension \(D\) whose private sample complexities are \(v\logstar\br{D/v}\) and \(v+\logstar D\) (upto polylog factors), respectively. Second,~\citet{StemmerTsfadia2026} provided a counterexample to the proposed $\poly{v,\logstar D}$ bound even for $v=2$ by constructing classes that require $\Om{D\log D}$ examples, matching the general upper bound of \citet{moran2026}.

\subsection{Our contributions}
\label{sec:contributions}

We resolve the question of quantitative characterization by introducing a new complexity parameter, the \emph{\starad} that exactly characterises private PAC learning. Fix a realisable dataset $S$ and consider all possible ways of deleting a $1/k$ fraction of the examples in $S$. Running a randomised
learning algorithm $\learner$ on each of these resulting datasets gives
a set of distributions over hypotheses. Stable radius measures how much
probability mass these distributions share on hypotheses with small error. Informally, \emph{\starad} $\stableradius{\alpha}{\cH}$~(\Cref{def:stable-radius}) is the smallest integer $k$ for which there exists an algorithm $\learner$ that guarantees a common mass of at least $1/k$ on every realisable dataset $S$.

\noindent We write $\mprivsymbol\br{\cH;\alpha}$ for the least $n$ for which $\cH$ admits an $(\epsilon,\delta)$-DP, $(\alpha,\beta)$-PAC
learner.

\medskip
\noindent\begingroup\setlength{\fboxsep}{8pt}\fcolorbox{black!45}{black!2}{\begin{minipage}{\dimexpr\linewidth-2\fboxsep-2\fboxrule\relax}
        \begin{theorem}[Characterisation of private PAC sample complexity]\label{thm:main-characterisation}
            For any hypothesis class $\cH\subseteq\bc{0,1}^{\cX}$ with
            $K=\stableradius{\alpha}{\cH}$ and for any $\alpha<1/10$, we have
            \[
                \mprivsymbol\br{\cH;\alpha}=\Theta_\alpha\br{K\log K}.
            \]
        \end{theorem}
    \end{minipage}}\endgroup\par\medskip

\noindent Setting $k=1$ means that we delete the entire dataset and $\learner$ draws a hypothesis from a single distribution $Q$ irrespective of what $S$ was. Then, the common mass is simply the probability that a hypothesis drawn from $Q$ has error at most $\alpha$ on $S$. This recovers the pure-DP characterisation of~\citet{BeimelNS19}, which we recall in~\Cref{sec:intro-pure-dp}. \citet{ChenEtAl2024} consider the same quantity for general decision
problems. Given a set of models, they choose a single distribution over
decisions to maximise the probability of drawing a near-optimal decision in
the worst case over all models. The inverse of this probability is the
\emph{fractional covering number}. With realisable datasets as models and hypotheses of error
at most $\alpha$ as near-optimal decisions, it is exactly the quantity
$\nstab{1}{\cH}{\alpha}$ that we define in~\Cref{eq:lambda:pr-dim}.
\citet{ChenRakhlin2025} relate its logarithm to the representation dimension
of~\citet{BeimelNS19}. For zero error and datasets of a fixed size, the same quantity is the
fractional chromatic number of the contradiction graph
of~\citet{AlonEtAl2024}, which connects two realisable datasets if they
label some point differently. However, a distribution that does not depend on the
data is too restrictive for approximate DP, as $\nstab{1}{\cH}{\alpha}$ can
be arbitrarily large even when the~\starad is
constant~(\Cref{sec:stable-radius}).

\noindent\emph{VC and Littlestone dimensions.}
As we saw above, classes with the same VC and Littlestone dimensions can have very different private sample complexities. To see how much they can differ, we first bound the \starad in terms of $v$ and $D$.

\begin{restatable}[Bounds on the \starad]{theorem}{dimensionBounds}\label{thm:stability-dimensions}
    Let $\cH\subseteq\bc{0,1}^{\cX}$ have VC dimension $v$
    and finite Littlestone dimension $D$. For every $\alpha\leq 1/16$,
    \[
        \max\bc{\frac{v}{\log(2v)},\logstar D}
        \lesssim
        \stableradius{\alpha}{\cH}
        \lesssim_\alpha D.
    \]
\end{restatable}

\noindent Combining the above bounds with~\Cref{thm:main-characterisation},
we recover the sample complexity upper bound of~\citet{moran2026}.
\[
    \max\bc{v,(\logstar D)\log\br{\logstar D}}
    \lesssim \mprivsymbol\br{\cH;\alpha}
    \lesssim_\alpha D\log D.
\]
Interestingly, we also improve the dependence on $D$ in the lower bound side of~\citet{AlonEtAl2019}
by a factor of $\log\br{\logstar D}$. A natural question to ask is whether the~\starad can vary independently between the upper and lower bounds. We show
in~\Cref{thm:stable-radius-interpolation} that for every fixed
$2\leq v\leq D$, almost the entire range of stable radii given
by~\Cref{thm:stability-dimensions} can be attained by classes with
VC dimension $v$ and Littlestone dimension $D$.

\section{Technical Overview}
\label{sec:technical-overview}

Our proof of~\Cref{thm:main-characterisation} follows the approach
of~\citet{BeimelNS19} for pure DP PAC learning. Intuitively, they
prove both the upper and lower bounds using a single distribution over
hypotheses that is chosen independently of the data. We first recall
these arguments in~\Cref{sec:intro-pure-dp} and then show how to
extend them to approximate DP by allowing the distribution to depend
on part of the data in the rest of this section.

\subsection{Pure DP PAC Learning}
\label{sec:intro-pure-dp}

Consider a distribution $Q$ over binary classifiers. We would like to
choose $Q$ to maximise the probability of drawing an accurate
hypothesis in the worst case over all realisable datasets $S$. More
precisely, for $\alpha\in\br{0,1/2}$, define
\begin{equation}\label{eq:lambda:pr-dim}
    \frac{1}{\nstab{1}{\cH}{\alpha}}
    \coloneqq \sup_Q \inf_S \Pr_{h\sim Q}\bs{\err_S(h)\leq\alpha},
\end{equation}
where $S$ ranges over all $\cH$-realisable datasets. As noted above,
$\log\nstab{1}{\cH}{1/4}=\prdim(\cH)\pm\bigO{1}$~\citep{ChenRakhlin2025},
where $\prdim$ is the probabilistic representation dimension of
\citet{BeimelNS19}; we include a short proof for improper
predictors over finite datasets in~\Cref{prop:prdim}. Here, we provide
a brief sketch of how this
quantity controls the sample complexity of pure DP PAC learning.

\noindent\emph{Upper bound} First, the algorithm chooses the distribution $Q$ so that, on every realisable $S$, the hypotheses \(h\) with \(\err_S(h)\leq\frac{1}{16}\) have probability mass under $Q$ at least $1/(2\nstab{1}{\cH}{1/16})$. Then, run the exponential mechanism~\citep{McSherryT07} with base distribution
$Q$ and score $-n\err_S(h)$. By the standard utility guarantee of the
exponential mechanism (\Cref{lem:exponential-mechanism}) and the
generalisation theorem for DP algorithms~\citep{DworkEtAl2015}, we get
$n\gtrsim\log\nstab{1}{\cH}{1/16}$ examples suffice to achieve population error at most $1/4$ with probability at least $3/4$.

\noindent\emph{Lower bound} Let $\learner$ be a $(1,0)$-DP,
$(1/4,1/4)$-PAC learner on $n$ examples and let $Q$ be its output
distribution on a fixed dummy dataset $T_0$ of size $n$. Applying the
PAC guarantee to the uniform distribution over each realisable dataset
$S$ and using group privacy, we get
\begin{equation}\label{eq:pure-dp-lower-bound}
    \tfrac34 e^{-n}
    \leq \inf_S\Pr_{h\sim Q}\bs{\err_S(h)\leq 1/4}
    \leq \frac{1}{\nstab{1}{\cH}{1/4}},
\end{equation}
where the last inequality follows from~\Cref{eq:lambda:pr-dim}.
Hence, $n\geq\log\nstab{1}{\cH}{1/4}-\log(4/3)$.

\subsection{From pure to approximate DP}
\label{sec:approximate-dp}

The difficulty in extending~\Cref{eq:pure-dp-lower-bound} to
approximate DP is that we may have to change all $n$ examples in the
input to obtain $T_0$. Then, using group privacy with a
$(1,\delta)$-DP learner gives
\begin{equation}\label{eq:approx-dp-group-privacy}
    \Pr_{h\sim Q}\bs{\err_S(h)\leq 1/4}
    \geq \tfrac34 e^{-n}-\delta\sum_{i=1}^{n}e^{-i}
    = \tfrac34 e^{-n}-\tfrac{\delta(1-e^{-n})}{e-1}.
\end{equation}
For $\delta=n^{-2}$, the right-hand side
of~\Cref{eq:approx-dp-group-privacy} is negative for large $n$, making
the bound vacuous. We would like to avoid this by comparing the
learner's outputs on samples differing in fewer examples. For this,
consider a realisable dataset $S$ and we say $B$ is a
\emph{$k$-neighbour} of $S$, denoted by $B\sim_k S$, if $B$ is
obtained by removing a $1/k$ fraction of examples in $S$. We now allow
the distribution $Q$ in~\Cref{eq:lambda:pr-dim} to depend on the
remaining $1-1/k$ fraction of $S$. This gives a family of
distributions $Q_B$, one for running \(\learner\) on each dataset $B$.

However, even if every $Q_B$ assigns large probability mass to
accurate hypotheses, different $Q_B$ could assign this mass to
entirely different ones and thus an accurate output could reveal which
examples were deleted from $S$. We therefore consider the probability
that all $Q_B$ share on accurate hypotheses. For a fixed $h$, the
probability mass shared by all these distributions on $h$ is simply
$\min_{B\sim_k S}Q_B(h)$. Summing over all accurate hypotheses gives
\[
    \sum_{h:\err_S(h)\leq\alpha}\min_{B\sim_k S}Q_B(h).
\]

As in~\Cref{eq:lambda:pr-dim}, we choose the family of distributions
$Q_B$ to maximise this common mass in the worst case over all
realisable $S$; we denote the resulting supremum by
$1/\nstab{k}{\cH}{\alpha}$. As $k$ increases, each $k$-neighbour
retains a larger fraction of $S$, allowing $Q_B$ to depend on more of
the data. At the same time, the required common mass $1/k$ decreases.
Thus, recall that the \emph{\starad} $\stableradius{\alpha}{\cH}$ is
the smallest integer $k$ for which $\nstab{k}{\cH}{\alpha}\leq k$. We
formally define \starad in~\Cref{def:stable-radius}.

\subsection{Lower bound}
\label{sec:overview-lower}

\begin{restatable}[Sample complexity lower bound]{theorem}{sampleLowerBound}\label{thm:stability-sample-lower}
    Let $\cH\subseteq\bc{0,1}^{\cX}$ and $0<\alpha<1/2$. If
    $K=\stableradius{\alpha}{\cH}$, every $(1,n^{-2})$-DP,
    $(\alpha,1/4)$-PAC learner for $\cH$ requires $n=\Om{K\log K}$
    examples.
\end{restatable}

\noindent In the pure-DP argument of~\Cref{eq:pure-dp-lower-bound}, group privacy across all $n$ examples ensures that on a fixed dummy dataset $T_0$, \(\learner\) outputs a hypothesis accurate on any $S$ with probability at least $\tfrac34 e^{-n}$. Under approximate DP, we instead compare the learner's output on $k$-neighbours $B$ formed by deleting only a $1/k$ fraction of $S$. As we show later, this replaces the $e^{-n}$ factor in~\eqref{eq:pure-dp-lower-bound} with $(1 - e/k)^n$. More precisely, let $\learner$ be a $(1,\delta)$-DP, $(\alpha,1/4)$-PAC
learner for $\cH$ on $n$ examples and assume that for every $k\geq 3$,
\begin{equation}\label{eq:lower-common-mass}
    \tfrac34(1-e/k)^n-n\delta\leq\frac{1}{\nstab{k}{\cH}{\alpha}}.
\end{equation}

\noindent For $\delta = n^{-2}$, set $k = \ceil{2en/\log n}$. Then $en/k \le \frac{1}{2}\log n$, so for sufficiently large $n$ we get \(\br{1 - \frac{e}{k}}^n=\Om{n^{-1/2}}.\) Since $n^{-1/2}$ is much larger than both $n\delta = 1/n$ and $1/k = O((\log n)/n)$, the left-hand side of~\eqref{eq:lower-common-mass} is at least $1/k$ for all sufficiently large $n$. This gives $\nstab{k}{\cH}{\alpha} \le k$. Because $K$ is the smallest integer with this property, we have $K =\bigO{n/\log n}$. Hence $n = \Om{K \log K}$.

It remains to prove~\eqref{eq:lower-common-mass}. Fix a realisable
dataset $S$. For each $B\sim_k S$, let $Q_B$ be the learner's output
distribution on $n$ independent uniform samples from $B$. For each
hypothesis $h$, let $B_h$ be the $k$-neighbour of $S$ on which the
learner is least likely to output $h$. Now run $\learner$ on a sample
$T\sim S^n$ from $S$ and let $\hat h$ be its output. Write $p(S)$ for
the probability that $\hat h$ is accurate on $S$ and all $n$ examples
in $T$ lie in $B_{\hat h}$.

\medskip
\noindent\textbf{Upper bounding $p(S)$ by the common mass.} Fix an
accurate $h$. Conditioned on the event that all $n$ examples in $T$
lie in $B_h$, they are independent uniform samples from $B_h$ and
$\learner$ outputs $h$ with probability $Q_{B_h}(h)$. As this event
has probability at most one, summing over accurate $h$ gives
\[
    p(S)\coloneqq\Pr_{T\sim S^n,\,\learner}\bs{\err_S(\hat h)\leq\alpha,\;
        T\subseteq B_{\hat h}}
    \leq\sum_{h:\,\err_S(h)\leq\alpha}\min_{B\sim_k S}Q_B(h).
\]

\medskip
\noindent\textbf{Lower bounding $p(S)$ using privacy.} By the PAC
guarantee, $\hat h$ is accurate on $S$ with probability at least $3/4$.
We also need its worst-case neighbour $B_{\hat h}$ to contain all
examples in $T$. If $T$ were drawn independently of $B_{\hat h}$, each
example would lie outside $B_{\hat h}$ with probability $1/k$. However,
$B_{\hat h}$ depends on the output, which depends on $T$.

To get around this, we replace one example $z\in T$ by a fresh sample
from $S$. Let $\hat h'$ be the learner's output on the modified dataset.
Then $z$ is independent of $\hat h'$ and the worst-case neighbour of
$\hat h'$ omits $z$ with probability $1/k$. By $(1,\delta)$-DP, we get
\[
    \Pr\bs{z\notin B_{\hat h}}
    \leq e\Pr\bs{z\notin B_{\hat h'}}+\delta
    =\frac ek+\delta.
\]

\noindent The same argument applies when we additionally require the
output to be accurate and its worst-case neighbour to contain all the
examples considered so far. Applying this iteratively one example at a
time gives
\[
    p(S)\geq\tfrac34(1-e/k)^n-n\delta.
\]
As the arguments above apply to every realisable dataset $S$,
\Cref{def:neighbour-stability} gives
\[
    \tfrac34(1-e/k)^n-n\delta
    \leq\inf_S p(S)
    \leq\frac{1}{\nstab{k}{\cH}{\alpha}},
\]
which proves~\eqref{eq:lower-common-mass}. We prove a more general statement in~\Cref{sec:lower-bounds}. For every
$\delta\leq K^{-2}$, \Cref{thm:general-lower} gives a lower bound in
terms of $\nstab{k}{\cH}{\alpha}$ for all $1\leq k<K$.

\subsection{Upper bound}
\label{sec:overview-upper}

\begin{restatable}[Sample complexity upper bound]{theorem}{sampleUpperBound}\label{thm:stability-sample-upper}
    \rightskip=0pt plus 2em
    For $\alpha,\delta\leq 1/10$, every hypothesis class
    $\cH$ with
    $K=\stableradius{\alpha}{\cH}<\infty$ admits a $(1,\delta)$-DP,
    $(\alpha,1/4)$-PAC learner using $O_\alpha\br{K\log(K/\delta)}$
    examples.
\end{restatable}

\noindent Recall that in the pure-DP argument~(\Cref{sec:intro-pure-dp}),
we used a single distribution $Q$ over hypotheses as the base
distribution for the exponential mechanism. By definition of $K$, we
can now obtain distributions $Q_B$ such that on every realisable sample
$T$,
\begin{equation}\label{eq:upper-mass}
 \sum_{h:\,\err_T(h)\le\alpha}\ \min_{B\sim_KT}Q_B(h)\ge\frac1{2K}.
\end{equation}

\noindent However, unlike the distribution $Q$ for pure DP, the distributions $Q_B$ depend on the data, so we cannot use them directly in the exponential mechanism. Here we briefly sketch the three steps of our approach to solve this problem. We first look at a reinterpretation of the exponential mechanism in terms of subsampling.

\paragraph{Exponential mechanism through subsampling.}
Recall that the exponential mechanism assigns weight
$Q(h)e^{-\epsilon n\err_S(h)/2}$ to each $h$. Equivalently, if we form
$T$ by deleting each example of $S$ independently with probability
$e^{-\epsilon/2}$, then
\begin{equation}\label{eq:pure-dp-subsampling}
    Q(h)e^{-\epsilon n\err_S(h)/2}
    =\bE_T\bs{Q(h)\one\bc{\err_T(h)=0}},
\end{equation}
as $h$ has zero error on $T$ exactly when all examples that it
mislabels are deleted. Privacy here only relies on the score inside
the expectation being monotone under deletion, i.e., deleting an
example from $T$ can only increase it. To see why, pair each subsample that contains the differing example with the one obtained by deleting
it. The resulting subsample is common to both datasets and its score
is at least as large. Now since the differing example is excluded with
probability $e^{-\epsilon/2}$, changing that example can only alter
each weight by at most a factor of $e^{\epsilon/2}$. Thus, for a score
$s\br{T,h}$ that is monotone under deletion, sampling $h$ proportionally
to $\bE_T[s(T,h)]$ is $(\epsilon,0)$-DP~\citep{brown,RubinsteinGeHopkins2026}.
It remains to construct such a score from $Q_B$.

\paragraph{Monotonisation.}
Fix a number of deletions $r$ and let $m=Kr$. Then, \neighbourstability
gives us weights $Q_B(h)$ for samples $B$ of size $b=m-r=(1-1/K)m$,
as the $b$-subsets of a size-$m$ sample are its $K$-neighbours. To apply
the subsampling argument, we need to extend these weights to larger
samples $T$ of size $b\leq|T|\leq m$ while ensuring monotonicity under
deletion. We do so using a construction similar to that
of~\citet{LinderEtAl2025}.

As every $b$-subset $B$ of $T$ can be reached by deletions, the largest
weight we can assign to $h$ on a sample $T$ while preserving monotonicity
under deletion is $\min_{B\subseteq T,\,|B|=b}Q_B(h)$. Then, restricting
ourselves to hypotheses that make at most $\alpha m$ mistakes gives the score
\begin{equation}\label{eq:score}
 q(T,h)=\ind\bc{|T|~\err_T(h)\le\alpha m}\min_{B\subseteq T,|B|=b}Q_B(h).
\end{equation}

\noindent Monotonising an arbitrary family of distributions could leave
zero weight on every hypothesis. \Neighbourstability guarantees that
we can choose the $Q_B$, as in~\eqref{eq:upper-mass}, so that the
accurate hypotheses retain total weight $\Om{1/K}$ on every realisable
sample of size $m$.

\paragraph{Approximate privacy using the truncated exponential mechanism.}
We then average the scores over subsamples,
as in~\eqref{eq:pure-dp-subsampling}. If $q$ were defined and monotone
all the way down to the empty set, this would yield pure DP. As it is
only defined down to size $b$, subsamples of size $b$ that contain the
differing example cannot be paired. We absorb their weight
into $\delta$.

We would therefore like to assign very little weight to subsamples
of size $b$. However, recall that the privacy argument pairs each
subsample containing the differing example with a subsample of one
smaller size and these successive sizes must receive comparable
weights. We therefore use geometric weights. This way, a single
deletion changes the coefficient by only a constant factor, but after $r$
successive deletions to reach size $b$, the weight is reduced exponentially. Given a dataset $S$ of size $n=\Theta(m)$, let $T_j\subseteq S$ be
a uniform subsample of size $m-j$. We assign each hypothesis $h$ weight
\begin{equation}\label{eq:trunc}
 W_S(h)=\sum_{j=0}^r2^{-j}\,\bE_{T_j}\left[q(T_j,h)\right].
\end{equation}

\begin{figure}[t]
    \centering
    \definecolor{differing}{HTML}{154F9D}
    \definecolor{unpaired}{HTML}{B4501E}
    \begin{tikzpicture}[
        x=1pt,y=1pt,
        every node/.style={font=\small,inner sep=0pt,anchor=base,yshift=-2.5pt},
        arr/.style={-{Stealth[length=4pt,width=3.3pt]},line width=.5pt,black!75}]
        \path (0,0) rectangle (\linewidth,0);
        \foreach \x/\lab in {21/{Size},88/{From $S$},189/{Common after deletion},
                             290/{From $S'$},383/{Weight of $\bE[q(T_j,h)]$}}
            \node at (\x,124) {\lab};
        \draw[black!48,line width=.35pt] (5,114) -- (429,114);

        \foreach \y/\s/\p/\points/\half in {
            101/{m=6}/0/{1,2,3,4,5}/29,
            75/5/{-1}/{2,4,6,8}/25,
            49/4/{-2}/{1,5,7}/20,
            23/{b=3}/{-3}/{3,8}/14}{
            \node at (21,\y) {$\s$};
            \node at (88,\y) {$\bc{\points,{\color{differing}\boldsymbol z}}$};
            \node at (290,\y) {$\bc{{\color{differing}\boldsymbol{z'}},\points}$};
            \node at (383,\y) {$2^{\p}$};
            \ifnum\y>23
                \node at (189,\y-26) {$\bc{\points}$};
                \foreach \side in {-1,1}
                    \draw[arr] ({189+\side*(107-\half)},\y-7.5)
                        .. controls +(0,-10) and +(\side*22,0)
                        .. (189+\side*\half,\y-26);
            \fi
        }
        \draw[black!60,line width=.4pt] (88,8) -- (290,8);
        \node at (189,-3) {$q$ undefined at size $2$};
        \draw[arr,unpaired] (383,15.5) -- (383,5.2);
        \node[unpaired,font=\footnotesize,anchor=base west] at (387,10)
            {unpaired};
        \node[unpaired,draw,line width=.4pt,fill=unpaired!8,
            rounded corners=2pt,inner xsep=5pt,inner ysep=3pt]
            at (383,-3) {absorbed into $\delta$};
    \end{tikzpicture}
    \caption{The truncated exponential mechanism       for $m=6$ and $r=3$.
        Deleting the differing examples $z$ and $z'$ gives the same
        subsample and can only increase the score. At size $b$,
        deletions give $\bc{3,8}$, on which $q$ is undefined. These
        subsamples remain unpaired, but their total weight is at most
        $1/8$ ($O(K2^{-r})$ after normalising), which is
        absorbed into $\delta$.}
    \label{fig:sizes}
\end{figure}
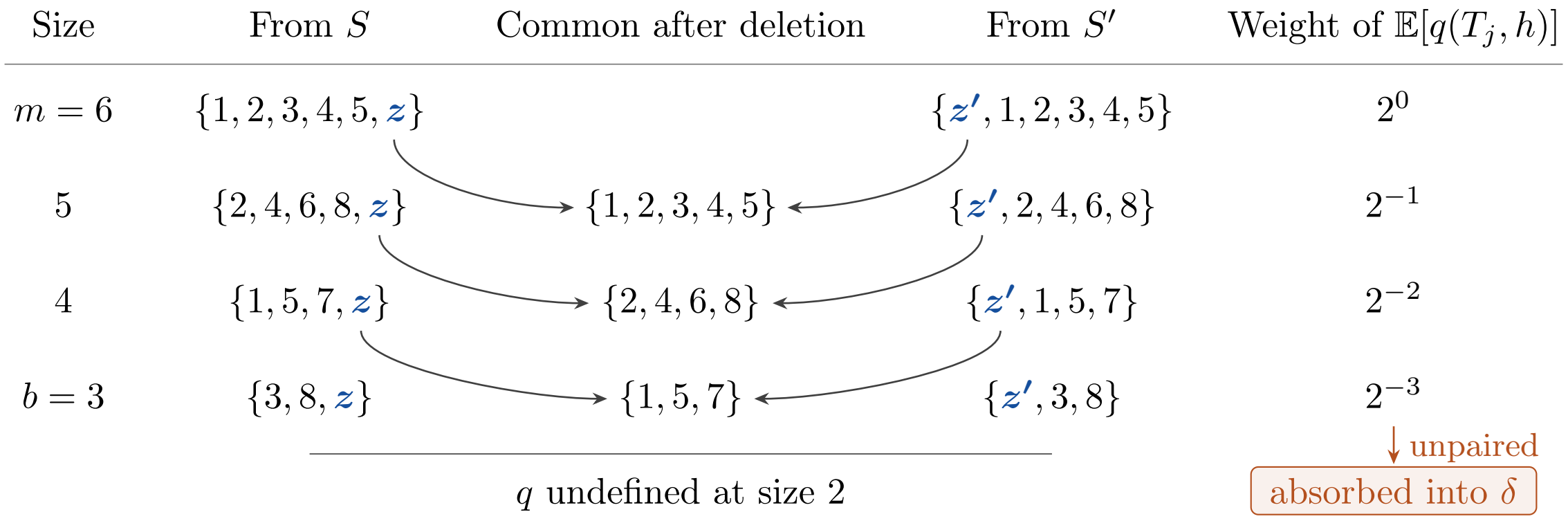

\noindent The \emph{truncated exponential mechanism} (\figureref{fig:sizes})
uses these weights to sample a hypothesis. Since $\sum_h q(T,h)\leq 1$,
the unpaired subsamples of size $b$ contribute at most $2^{-r}$,
whereas those of size $m$ contribute at least $1/(2K)$ on realisable
datasets. Then, the resulting additive
privacy loss is $O(K2^{-r})$, which is at most $\delta$ for
$r=\Theta(\log(K/\delta))$. As $m=Kr$, this uses
$n=\Theta(K\log(K/\delta))$ examples.

\paragraph{Utility.}
As in the exponential mechanism, we want to show that hypotheses with
large population error receive much less total weight in $W_S$ than
the $\Om{1/K}$ weight guaranteed by~\eqref{eq:upper-mass}. By definition, a positive score already forces a hypothesis to make very few mistakes on $T$. However, a hypothesis drawn from $Q_B$ depends on $B\subseteq T$ and may overfit it, so we cannot simply apply a concentration bound to a fixed hypothesis.

Instead, we track how the expected score of a bad hypothesis shrinks
as $T$ grows one example at a time. Fix $h$ with $\err_P(h)>1/4$ and,
for $b\leq t\leq m$, let $A_t$ be its expected score on $T\sim P^t$.
For $t>b$ and a uniform element $(x,y)$ of $T$, we show
in~\Cref{sec:upper-bounds} that
\begin{equation}\label{eq:decay}
 \tfrac45 A_t\le\bE\bs{q(T,h)\ind\bc{h(x)=y}}\le\tfrac34 A_{t-1}.
\end{equation}

Here, the left-hand side holds because a positive score requires $h$ to be right on at least a $1-\alpha m/\abs{T}\geq 4/5$ fraction of the sample $T$ (since $\alpha\leq 1/10$ and $\abs{T}\geq b\geq m/2$). The right-hand side holds because removing $(x,y)$ cannot lower the score, and $(x,y)$ is independent of the rest of $T$, so $h$ gets it right with
probability less than $3/4$. Note here that \(4/5\) and \(3/4\) represent the empirical and population accuracies respectively.

This gap between empirical and population accuracy gives
$A_t\leq\frac{15}{16}A_{t-1}$. Writing $r=m-b$ and iterating from
size $b$ gives $A_{m-j}\leq(15/16)^{r-j}A_b$. Since the scores on any
sample of size $b$ sum to at most one, summing over all $h$ with
$\err_P(h)>1/4$ bounds their total expected score at size $m-j$ by
$(15/16)^{r-j}$. Averaging with the weights $2^{-j}$, their total
expected weight in $W_S$ is $\bigO{(15/16)^r}$, which is much smaller
than $1/K$ for $r=\Theta(\log(K/\delta))$.  \Cref{sec:upper-bounds} makes this precise and then reduces the
population error from $1/4$ to $\alpha$, completing the proof
of~\Cref{thm:stability-sample-upper}.

\section{Stable Radius}
\label{sec:stable-radius}

Recall from~\Cref{sec:approximate-dp} that \(B\sim_k S\) if \(B\) is
obtained by deleting a \(1/k\) fraction of the examples in \(S\). For
a randomised algorithm \(\learner\) that takes a labelled dataset
\(B\) and outputs a binary predictor, let \(Q_B\) denote its output
distribution on \(B\). We now formally define the~\starad.

\begin{definition}[\Neighbourstability and \starad]
    \label{def:neighbour-stability}\label{def:stable-radius} Let
    \(\cX\) be a finite domain, $\cH\subseteq\bc{0,1}^{\cX}$,
    $k\in\bZ_+$, and $\alpha<1/2$.  The \emph{\neighbourstability} of
    $\cH$ at $k,\alpha$ is defined as
    \[
        \frac{1}{\nstab{k}{\cH}{\alpha}}
        \coloneqq \sup_{\learner}\inf_S
        \sum_{h:\,\err_S(h)\leq\alpha}
        \min_{B\sim_k S} Q_B(h),
    \]
    where $S$ ranges over all $\cH$-realisable datasets. The
    \emph{\starad} $\stableradius{\alpha}{\cH}$ is the smallest
    integer $k\geq 1$ for which $\nstab{k}{\cH}{\alpha}\leq k$. If no
    such integer exists, we set $\stableradius{\alpha}{\cH}=\infty$.
\end{definition}

\begin{remark}\label{remark:measure} The characterisation
    in~\Cref{thm:main-characterisation} can be extended to infinite
    domains under suitable measurability assumptions. In particular,
    suppose that \(\cX\) and the output space of each learner are
    standard Borel spaces and  every \(h\in\cH\) is measurable. The
    main technical steps are to replace probability mass functions by
    measures. In particular, the common mass
    in~\Cref{def:stable-radius} is given by the mass assigned to
    accurate predictors by the largest measure dominated by every
    \(Q_B\) for \(B\sim_k S\). For simplicity, we restrict ourselves
    to finite domains in this draft and leave the formal treatment of
    infinite domains to future work.
\end{remark}

As \(k\) increases, the algorithm has access to a larger fraction of
the dataset. In particular, given a \(j\)-neighbour of \(S\) for
\(j>k\), we can obtain a \(k\)-neighbour by deleting some more
examples. Thus, we expect \(\lambda_k(\cH,\alpha)\) to be
non-increasing in \(k\). We also show in~\Cref{lem:stable-radius-one}
that the stable radius is subadditive under unions. We will use this
property in~\Cref{thm:stable-radius-interpolation} to show that the
stable radius can be varied while keeping both the VC and Littlestone
dimensions fixed.

\begin{lemma}\label{lem:stable-radius-one} Let
    $\cF,\cG\subseteq\bc{0,1}^{\cX}$ be nonempty and let $\alpha<1/2$.
    \begin{itemize}[leftmargin=1.5em,topsep=4pt,itemsep=2pt,parsep=0pt]
        \item \emph{Monotonicity.}
              $\nstab{j}{\cF}{\alpha}\leq\nstab{k}{\cF}{\alpha}$
              for all integers $1\leq k\leq j$.
        \item \emph{Unions.}
              $\max\bc{\stableradius{\alpha}{\cF},\stableradius{\alpha}{\cG}}
                  \leq \stableradius{\alpha}{\cF\cup\cG}
                  \leq \stableradius{\alpha}{\cF}+\stableradius{\alpha}{\cG}$.
    \end{itemize}
\end{lemma}

\noindent We prove the lemma in Appendix~\ref{app:stable-radius-properties}.
Recall from~\Cref{thm:stability-dimensions} that for a class of VC
dimension \(v\) and Littlestone dimension \(D\), the~\starad is at
least \(\Om{\max\bc{v/\log(2v),\logstar D}}\) and can be at most
\(O_\alpha(D)\). We now show that, even with both dimensions fixed,
every intermediate value can be attained up to an additional factor
of \(\log\br{\logstar D}\) in the lower bound.

The key observation is that adding a single hypothesis to a class can
increase its stable radius by at most one. This is because a class
consisting of a single hypothesis \(h\) has stable radius one, since
the algorithm can always output \(h\). Applying the second part
of~\Cref{lem:stable-radius-one} gives \(\stableradius{\alpha}{\cF}\leq
\stableradius{\alpha}{\cF\cup\{h\}}\leq
\stableradius{\alpha}{\cF}+1\). It therefore suffices to construct two
nested classes with the same VC and Littlestone dimensions and
sufficiently different stable radii. We can then add the hypotheses of
the larger class to the smaller one, one at a time, without changing
either dimension. For the smaller class, we take the union class
of~\citet{DharangutteSanyal2026} which consists of all labllings of
\(v\) points and the thresholds on \(\bs{2^D -1}\). This class has VC
dimension \(v\) and Littlestone dimension \(D\). We obtain the larger
class by adjoining a copy of the class of~\citet{StemmerTsfadia2026}
on a disjoint part of the domain so that it does not increase the
Littlestone dimension.

\begin{theorem}
    \label{thm:stable-radius-interpolation}
    Fix $\alpha\leq 1/16$ and integers $2\leq v\leq D$. There exist constants \(c_\alpha,C_\alpha>0\) such that every integer \(K\) in the range
    \[
        C_\alpha\max\bc{\frac{v}{\log v},\logstar D\log\br{\logstar D}}
        \leq K\leq c_\alpha D
    \]
    is the \starad of some finite binary class $\cH$ with VC dimension
    $v$ and Littlestone dimension $D$.
\end{theorem}

\noindent We prove~\Cref{thm:stable-radius-interpolation}
in~\Cref{sec:radius-interpolation}. It follows that, even with both VC
and Littlestone dimensions fixed, all orders of private sample
complexity between the two bounds in~\Cref{sec:contributions} are
attained by some hypothesis class, upto a factor of $\log \logstar D$ in the lower bound, thereby proving that private sample
complexity can vary arbitrarily between these bounds for fixed VC and Littlestone
dimension.

\paragraph{Lines over $\bF_p$.} The first part
of~\Cref{lem:stable-radius-one} tells us that
\(\nstab{k}{\cH}{\alpha}\) is non-increasing in \(k\). We now give an
example where \(\nstab{1}{\cH}{\alpha}\) is arbitrarily large
even though the stable radius is constant.

Consider the class $\Line{p}=\bc{h_{a,b} : a,b\in\bF_p}$ of lines over
$\bF_p^2$, where $p$ is prime and $h_{a,b}(x,y)=\one\bc{y=ax+b}$ for
$(x,y)\in\bF_p^2$.  \citet{FeldmanXiao2014} showed that pure-DP
learning of $\Line{p}$ requires $\Om{\log p}$ examples, whereas
approximate-DP learning needs a sample size independent of $p$.  We
show how this separation can be proven from the behaviour of
$\nstab{k}{\Line{p}}{\alpha}$ as $k$ increases. For any $\alpha\leq
    1/4$ and $k\geq 3/\alpha$, we have
\begin{equation}\label{eq:lines-stability}
    \nstab{1}{\Line{p}}{\alpha}=\Om{p},
    \qquad
    \nstab{k}{\Line{p}}{\alpha}\leq 3.
\end{equation}

\noindent In particular, taking $k=\ceil{3/\alpha}$ gives
$\stableradius{\alpha}{\Line{p}}\leq\ceil{3/\alpha}$, independently of $p$.

\noindent For $k=1$, the algorithm receives no examples. We show that any fixed
predictor is inaccurate on most of the following samples.
Associate with each line $L=\bc{(x,ax+b):x\in\bF_p}$ the sample $S_L$ consisting of $p-1$ copies of each of the \(p\) points on $L$ labelled~$1$ and one copy of every point in $\bF_p^2\setminus L$ labelled~$0$. Fix any predictor $h:\bF_p^2\to\bc{0,1}$ and let $\mu$ and \(X\) be the fraction of points in $\bF_p^2$ and \(L\) respectively where $h$ predicts~$1$. Then, the error of $h$ on $S_L$ is
\[
    \err_{S_L}(h)
    =\frac{1}{2}(1-X)+\frac{1}{2}\cdot\frac{p\mu-X}{p-1}
    =\frac{1}{2}-\frac{p}{2(p-1)}(X-\mu).
\]
Now draw $a,b$ independently and uniformly from $\bF_p$. For each
$x$, $ax+b$ is uniform on $\bF_p$, and hence $\bE\bs{X}=\mu$.
Moreover, the random variables $h(x,ax+b)$ are pairwise independent,
giving $\operatorname{Var}(X)\leq 1/(4p)$. Since $\alpha\leq 1/4$,
Chebyshev's inequality gives $\Pr_L\bs{\err_{S_L}(h)\leq\alpha}\leq 4/p$. Averaging over $h\sim Q$, we see that for every distribution $Q$,
there exists a line $L$ for which $Q$ assigns probability at most
$4/p$ to hypotheses that are accurate on $S_L$. Thus,
$\nstab{1}{\Line{p}}{\alpha}\geq p/4$.

Now suppose that $k\geq 3/\alpha$. Any two distinct positive points
determine the target line. Thus, a natural deterministic algorithm is
to output the line through two distinct positive points in $B$.
If $B$ contains only one
distinct positive point, output its indicator, and if it contains no
positive points, output the zero predictor. This algorithm is consistent with $B$ and therefore has error at most
$1/k$ on $S$. However, its common mass in~\Cref{def:neighbour-stability}
can be zero. To see this, consider a dataset $S$ consisting of $k-1$
copies of a positive point $x$ and one copy of another positive point
$y$ on the same line. Deleting $y$ gives the indicator of $x$, whereas
deleting a copy of $x$ gives the line through $x$ and $y$.

To get around this, our algorithm picks uniformly at random among
whichever of these three predictors are defined on $B$, namely
\begin{enumerate*}[label=(\roman*)] \item the zero predictor,
    \item the indicator of the most frequent positive point in $B$, and
    \item the line through two distinct positive points in
          $B$.\end{enumerate*} If at most an $\alpha$ fraction of $S$ is positive, the zero predictor
is accurate. Otherwise, $S$ contains more than $\alpha|S|\geq 3|S|/k$
positive examples. If all but at most $|S|/k$ of these lie at a single
point $x$, every $k$-neighbour retains more than $|S|/k$ copies of $x$.
Hence, $x$ is the unique most frequent positive point in every
$k$-neighbour and its indicator has error at most $1/k$ on $S$. In all other cases, every $k$-neighbour retains at least two distinct
positive points, which determine the target line.
Thus, all neighbours assign probability at least $1/3$ to the same
accurate predictor, giving $\nstab{k}{\Line{p}}{\alpha}\leq 3$.

\section{Characterisation of Private PAC Sample Complexity}
\label{sec:characterisation}

In the previous section, we established \neighbourstability{} for \(\Line{p}\) by explicitly constructing a family of distributions that share
probability mass on a single accurate predictor. For a general
hypothesis class, this mass may be spread over many predictors. We now
show how privacy forces the existence of such common mass
and, conversely, how this mass can be used to construct a private
learner. Together, \Cref{thm:stability-sample-lower,thm:stability-sample-upper}
prove~\Cref{thm:main-characterisation}.

\subsection{Lower Bound}
\label{sec:lower-bounds}

In this section, we establish a lower bound on the sample complexity
of private learning a hypothesis class in terms of its stable radius.
We start by proving the following more general statement and then
obtain~\Cref{thm:stability-sample-lower} as a corollary.

\begin{theorem}
    \label{thm:general-lower}
    Let $\cH$ be a hypothesis class and $\alpha<1/2$, and write
    $\lambda_k=\nstab{k}{\cH}{\alpha}$.  If
    $K=\stableradius{\alpha}{\cH}\geq 2$ and $\delta\leq
        1/\min\bc{n,K}^2$, then every $(1,\delta)$-DP, $(\alpha,1/4)$-PAC
    learner for $\cH$ requires
    \[
        n=\Om{\max_{1\leq k<K}
            k\min\bc{\log\lambda_k,\log\frac1\delta}}
    \]
    examples.
\end{theorem}
\begin{proof}
    Let $\learner$ be a $\br{1,\delta}$-DP, $\br{\alpha,1/4}$-PAC
    learner for $\cH$ on $n$ examples. It suffices to prove the stated
    lower bound on $n$ for each $1\leq k<K$. For $k\geq 3$, we first
    show
    \begin{equation}\label{eq:resampling-lower}
        \tfrac34(1-e/k)^n-\delta\min\bc{n,k/e}\leq\frac1{\lambda_k}.
    \end{equation}
    To show this, by~\Cref{def:neighbour-stability}, it suffices to
    find distributions $(Q_B)$ that share this much mass on accurate
    hypotheses for every realisable dataset $S$. Take $Q_B$ to be the
    learner's output distribution on $n$ independent uniform samples
    from $B$. Then for a realisable dataset $S$ and a hypothesis $h$,
    let $B_h\in\argmin_{B\sim_k S}Q_B(h)$ be its worst-case neighbour.
    Draw $T=\br{z_1,\ldots,z_n}\sim S^n$ and let $\hat h=\learner(T)$.
    Let $p_n$ be the probability that $\hat h$ is accurate on $S$ and
    all $n$ samples in \(T\) occur in $B_{\hat h}$.

    To see why $p_n$ lower bounds the common mass, consider an
    accurate hypothesis $h$. All $n$ samples drawn in \(T\) lie in
    $B_h$ with probability $\br{1-1/k}^n$. Conditional on this event,
    the draws are independent and uniform on $B_h$, so the learner
    outputs $h$ with probability $Q_{B_h}(h)$. Then, summing over
    accurate $h$ gives
    \[
        p_n=(1-1/k)^n
        \sum_{h:\err_S(h)\leq\alpha}\min_{B\sim_k S}Q_B(h)
        \leq \sum_{h:\err_S(h)\leq\alpha}\min_{B\sim_k S}Q_B(h).
    \]
    It therefore suffices to lower bound $p_n$ uniformly over $S$.
    For $0\leq i\leq n$, let $p_i$ be the probability that $\hat h$ is
    accurate on $S$ and the first $i$ draws in \(T\) lie in $B_{\hat
                h}$.  The PAC guarantee on the uniform distribution over $S$ gives
    $p_0\geq 3/4$. The difference \(p_{i-1}-p_i\) is the probability
    that the learner outputs an accurate hypothesis whose worst-case
    neighbour contains the first \(i-1\) examples but misses \(z_i\).
    This neighbour depends on \(z_i\) through the learner's output. To
    make the output independent of \(z_i\), write
    $\hat h'=\learner(T')$, where $T'$ is obtained from $T$ by
    replacing $z_i$ with a fresh uniform draw from $S$. For fixed
    draws, let
    $E_i=\bc{h:\err_S(h)\leq\alpha,\; z_1,\ldots,z_{i-1}\in B_h,\; z_i\notin B_h}$.
    Since $T$ and $T'$ differ in one example, applying $(1,\delta)$-DP
    to $E_i$ and averaging over the draws gives
    \[
        p_{i-1}-p_i
        = \Pr\bs{\hat h\in E_i}
        \leq e\Pr\bs{\hat h'\in E_i}+\delta
        = \frac{e}{k}\,p_{i-1}+\delta.
    \]
    The last equality holds because $T'$ has the same law as $T$ and
    shares $z_1,\ldots,z_{i-1}$ with it, while $z_i$ is independent of
    $(T',\hat h')$ and hence misses $B_{\hat h'}$ with probability
    $1/k$. Since $k\geq 3$, we have $0<1-e/k<1$. Iterating the
    recurrence from $p_0\geq 3/4$ gives
    \begin{align*}
        p_n
         & \geq \tfrac34(1-e/k)^n
        -\delta\sum_{j=0}^{n-1}(1-e/k)^j               \\
         & \geq \tfrac34(1-e/k)^n
        -\delta\min\bc{n,\sum_{j=0}^{\infty}(1-e/k)^j} \\
         & = \tfrac34(1-e/k)^n-\delta\min\bc{n,k/e}.
    \end{align*}
    Since this bound on $p_n$ holds for every realisable $S$, the same
    family $(Q_B)$ guarantees this much common mass on every such $S$.
    This proves~\Cref{eq:resampling-lower}.

    Now fix $3\leq k<K$. We use~\Cref{eq:resampling-lower} to show
    that $k\min\bc{\log\lambda_k,\log(1/\delta)}\lesssim n$.
    By the assumption on $\delta$, we have
    $\delta\min\bc{n,k/e}\leq\delta\min\bc{n,K}\leq\sqrt\delta$, so
    \begin{equation}\label{eq:resampling-sqrt-delta}
        \tfrac34(1-e/k)^n\leq\frac1{\lambda_k}+\sqrt\delta.
    \end{equation}

    \noindent Taking logarithms on both sides
    of~\Cref{eq:resampling-sqrt-delta} and multiplying by $k$
    introduces an additive term of order $k$.  To absorb this term, we
    first show that $k=\bigO{n}$.  Since $k<K$, by definition of the
    \starad, $\lambda_k>k$. Applying Bernoulli's inequality
    to~\Cref{eq:resampling-sqrt-delta}, we get
    \[
        \tfrac34\br{1-\frac{en}{k}}
        \leq\tfrac34(1-e/k)^n
        \leq\frac1{\lambda_k}+\sqrt\delta
        \leq\frac1k+\frac12.
    \]
    Rearranging gives $k\leq 4+3en$. Returning
    to~\Cref{eq:resampling-sqrt-delta}, we can also write it as
    $\tfrac34(1-e/k)^n\leq\frac1{\lambda_k}+\sqrt\delta\leq
        2\max\bc{1/\lambda_k,\sqrt\delta}$.  Taking negative logarithms
    and multiplying by $2k$ gives
    \[
        k\min\bc{\log\lambda_k,\log(1/\delta)}
        \leq 2k\min\bc{\log\lambda_k,\tfrac12\log(1/\delta)}
        \leq 2kn\log\frac1{1-e/k}+2k\log(8/3)
        \lesssim n.
    \]
    The last inequality uses $\log(1/(1-e/k))=\bigO{1/k}$ for $k\geq
        3$ and $k=\bigO{n}$. Since $k\leq 4+3en$ for every integer
    $3\leq k<K$, we also have $K=\bigO{n}$.

    It remains to prove the same sample bound for $k=1,2$, where the
    factor $1-e/k$ inside the recurrence is nonpositive. Let $Q$ be
    the learner's output distribution on a fixed sample of size $n$,
    and take $Q_B=Q$ for every neighbour $B$. Then the common mass on
    hypotheses accurate on $S$ is just their probability under $Q$.
    On $n$ independent uniform draws from any realisable $S$, the
    learner is accurate with probability at least $3/4$. Comparing
    these draws with the fixed sample by group privacy, as
    in~\eqref{eq:approx-dp-group-privacy}, gives
    \[
        \tfrac34 e^{-n}
        \leq\frac1{\lambda_k}+\frac{\delta}{e-1}
        \leq 2\max\bc{\frac1{\lambda_k},\delta}.
    \]
    Taking logarithms and using $k\leq 2$ gives
    $k\min\bc{\log\lambda_k,\log(1/\delta)}=\bigO{n}$.
    Maximising over $1\leq k<K$ completes the proof.
\end{proof}

\begin{proof}\textbf{of~\Cref{thm:stability-sample-lower}.} Let
    $\delta=n^{-2}$. As shown in~\Cref{thm:general-lower},
    $K=\bigO{n}$. Further, by definition of the \starad,
    $\lambda_{K-1}>K-1$. Thus, for $K\geq 3$, applying
    \Cref{thm:general-lower} with $k=K-1$ gives
    \[
        n=\Om{(K-1)\min\bc{\log(K-1),2\log n}}
        =\Om{K\log K}.
    \]
\end{proof}

\subsection{Down-stable scores and the truncated exponential mechanism}
\label{sec:mechanism}

In this section, we discuss two building blocks
for~\Cref{thm:stability-sample-upper} that might be of independent
interest. First, ~\Cref{def:down-stable-score} defines down stable
score functions and then~\Cref{lem:truncated-exponential} provides the
privacy guarantee for truncated exponential mechanisms using down
stable score functions. These are used directly for our generic
learner in~\Cref{sec:upper-bounds}.

\subsubsection{Down-stable scores}
\label{sec:down-stable-scores}

Suppose we wish to sample a predictor $h$ privately using a score
$s(S,h)$ that has high sensitivity to changes in \(S\). One way to
stabilise such a score is to average $s(T,h)$ over subsamples
$T\subseteq S$. Let $S$ and $S'$ be two neighbouring datasets. For a
subsample $T\subseteq S$ that contains the differing example, deleting
that example gives a subsample common to both $S$ and $S'$. If the
score has the property that it only increases or stays the same under
deletion, the score of every $T\subseteq S$ containing a differing
example $z$ can be bounded by $T\setminus\bc{z}$, which is common to
both neighbouring datasets.  This monotonicity property is captured by
the following special case of the down-stability condition of
\citet{RubinsteinGeHopkins2026}.

\begin{definition}\label{def:down-stable-score} A nonnegative score
    $s(T,h)$ is \emph{down-stable} on datasets \(T\) of sizes $b\ldots
        m$ if $\sum_h s(T,h)\leq 1$ for every $T$, and whenever $|T|>b$,
    we have $s(T,h)\leq s\br{T\setminus\bc{z},h}$ for every $h$ and $z\in
        T$.
\end{definition}

When the score is defined down to the empty dataset, we can remove the
differing example from every subsample that contains it. This is the
argument used for pure DP in~\Cref{lem:down-stable-sensitivity}.
However the score~(recall~\Cref{eq:score}) is defined only down to
size $b=m-r$. At that size, deleting one more example takes us outside
the domain of the score. We use the bound $\sum_h s(T,h)\leq 1$
in~\Cref{def:down-stable-score} to control the contribution of these
unpaired subsamples. Informally, their contribution is absorbed in the
\(\delta\) parameter; this is the truncated exponential mechanism we
discuss in the following section.

\subsubsection{Truncated exponential mechanism}
\label{sec:truncated-exponential}

We now give our general algorithm (\Cref{alg:truncated-exponential}),
which privately samples a predictor using any score that is
down-stable on sizes $m-r,\ldots,m$. For each $j=0,\ldots,r$, we
average the score \(s\br{T_j,h}\) over subsamples \(T_j\) of size
$m-j$ and give this average weight $2^{-j}$. Thus, the weights of two
consecutive sizes differ by a factor of two and the smallest size
\(m-r\) has weight only $2^{-r}$. We also add weight $\eta$ to a fixed
data-independent predictor $h_0$ to ensure that the normalising
constant is at least $\eta$ on every dataset, even when all the scores
vanish.

\begingroup
\RestyleAlgo{boxruled}
\LinesNumbered
\setlength{\algomargin}{1.6em}
\begin{algorithm2e}[t]
    \DontPrintSemicolon
    \caption{Truncated exponential mechanism}
    \label{alg:truncated-exponential}
    \KwIn{Dataset $S$ of size $n$, score $s$ that is down-stable on sizes
        $m-r,\ldots,m$, $\eta>0$ and a fixed predictor $h_0$.}
    For $0\leq j\leq r$, let $T_j$ be a uniform subsample of $S$ of size
    $m-j$, drawn without replacement\;
    $W_S(h)\gets\sum_{j=0}^{r}2^{-j}\,\bE_{T_j}\bs{s(T_j,h)}$\;
    $\widetilde W_S(h)\gets W_S(h)+\eta\,\one\bc{h=h_0}$\;
    \KwRet{$\hat h$ drawn with $\Pr\bs{\hat h=h\mid S}
            =\dfrac{\widetilde W_S(h)}{\sum_g\widetilde W_S(g)}$}\;
\end{algorithm2e}
\endgroup

\begin{lemma}[Truncated exponential mechanism]\label{lem:truncated-exponential}
    Fix integers $0\leq r\leq m$ with $m\geq 1$, a dataset size $n\geq
        5m$, a weight floor $\eta>0$, and a fixed predictor $h_0$. Let $s$
    be down-stable on sizes $m-r,\ldots,m$. Then,
    \Cref{alg:truncated-exponential} is $\br{1,2^{-r}/(2\eta)}$-DP.
\end{lemma}

\begin{proof}
    Fix neighbouring samples $S,S'$ differing at position $i$ and an
    output event $E$. Write $M_S(E)=\sum_{h\in E}\widetilde W_S(h)$ for
    its total weight. Subsamples that omit $i$, together with the extra
    weight $\eta$ on $h_0$, contribute the same weight on both inputs.
    We write $A(E)$ for this common weight, so that $A(E)\leq
        M_{S'}(E)$, and bound the weight of the subsamples of $S$ that
    contain $i$ in terms of $A(E)$.

    For any subsample $T$ of size $t>m-r$ that contains $i$,
    down-stability ensures that deleting $i$ can only increase the score
    $s(T,h)$. Moreover, the weight $2^{t-m}$ of size $t$ is split
    equally among the $\binom nt$ subsamples of this size. Hence, the
    coefficient of $T$ in $W_S(h)$, relative to that of the resulting
    subsample $T\setminus\bc{i}$ of size $t-1$, is
    \[
        \frac{2^{t-m}/\binom nt}{2^{t-1-m}/\binom n{t-1}}
        =\frac{2t}{n-t+1}\leq\frac{2m}{n-m+1}.
    \]
    Since distinct subsamples containing $i$ map to distinct subsamples
    omitting $i$ after deletion, their total weight on $E$ is at most
    $2m/(n-m+1)$ times the weight on $E$ from subsamples omitting $i$,
    and hence at most $2m/(n-m+1)$ times $A(E)$.

    It remains to bound the contribution of subsamples of size $m-r$
    that contain $i$, for which $s(T\setminus\bc{i},h)$ is not defined.
    A uniform subsample of this size includes position $i$ with
    probability $(m-r)/n$, and its scores sum to at most one, so these
    subsamples contribute total weight at most $\gamma=2^{-r}(m-r)/n$.
    Setting $L=1+2m/(n-m+1)$, we obtain
    \[
        M_S(E)\leq L A(E)+\gamma\leq L M_{S'}(E)+\gamma,
    \]
    and by symmetry the same bound holds with $S$ and $S'$ swapped.

    Finally, we account for the normalisation. Writing $Z_S$ for the
    total weight on $S$ and applying the reverse inequality to the full
    output space gives $Z_{S'}\leq L Z_S+\gamma$. Since
    $M_{S'}(E)/Z_{S'}\leq 1$, it follows that
    \[
        \frac{M_S(E)}{Z_S}
        \leq L\,\frac{M_{S'}(E)}{Z_{S'}}\cdot\frac{Z_{S'}}{Z_S}
        +\frac{\gamma}{Z_S}
        \leq L^2\frac{M_{S'}(E)}{Z_{S'}}+\frac{(1+L)\gamma}{Z_S}.
    \]
    For $n\geq 5m$ we have $L<3/2$ (so $L^2<e$ and $1+L<5/2$) and
    $\gamma\leq 2^{-r}/5$. The extra weight on $h_0$ guarantees
    $Z_S\geq\eta$, so the additive term is at most $2^{-r}/(2\eta)$.
\end{proof}

By~\Cref{lem:truncated-exponential}, each additional deletion halves
the additive privacy loss, which is measured relative to the floor
$\eta$.  In \Cref{sec:upper-bound-proof}, we instantiate this
mechanism using the score $q$ from~\Cref{eq:score}. Because $q$ stops
at size $b=m-r$, \Cref{lem:truncated-exponential} immediately yields
$(1,\delta)$-DP with $r=\Theta(\log(K/\delta))$ once
$\eta=\Theta(1/K)$ is chosen to match the $\Om{1/K}$ mass guaranteed
on realisable datasets.

\subsection{Upper Bound}
\label{sec:upper-bounds}
\label{sec:upper-bound-proof}

We now use the truncated exponential mechanism to construct our
private learner.

\sampleUpperBound* \noindent If $K=1$, all concepts agree everywhere
and a fixed predictor suffices. Suppose $K\geq 2$. We first give a
learner with population error at most $1/4$ and then reduce the error
to $\alpha$ using a standard amplification technique. Take
$r=\ceil{C\log(K/\delta)}$ for a sufficiently large universal constant
$C$, and let $m=Kr$. A $K$-neighbour of a sample of size $m$ has size
$b=m-r$. Choose the distributions $Q_B$ as in~\eqref{eq:upper-mass}.
For $b\leq |T|\leq m$, recall the score
\[
    q(T,h)=\one\bc{|T|\err_T(h)\leq\alpha m}
    \min_{B\subseteq T,\,|B|=b}Q_B(h).
\]
On a sample $S$ of size $n=10m$, run~\Cref{alg:truncated-exponential}
with score $q$ and extra weight $\eta=1/(16K)$ on the zero predictor.

\begin{lemma}\label{lem:score-properties}
    The score $q$ is down-stable on sizes $b,\ldots,m$. Moreover,
    $\sum_h q(T,h)\geq 1/(2K)$ for every realisable $T$ of size $m$.
\end{lemma}
\begin{proof}
    For any $B$ in the minimum, $q(T,h)\leq Q_B(h)$, so $\sum_h
        q(T,h)\leq 1$. When $|T|>b$, deleting an example can only reduce the
    mistake count and remove choices from the minimum. Thus $q$ is
    down-stable. When $|T|=m$, the $b$-subsets of $T$ are its
    $K$-neighbours, as $b=(1-1/K)m$, and the indicator is one exactly
    when $\err_T(h)\leq\alpha$. Hence, $\sum_h q(T,h)$ is the left-hand
    side of~\Cref{eq:upper-mass}, which is at least $1/(2K)$ for
    realisable $T$.
\end{proof}

\noindent For utility, we also need to show that hypotheses with large
population error receive much smaller weight. By definition, a
hypothesis with positive score has small error on $T$. However, as
discussed in~\Cref{sec:technical-overview}, this does not directly
bound its population error, because $Q_B$ may depend on the examples
in $B\subseteq T$. In the following lemma, we therefore take every $h$
with large error and track its expected score as we add examples to
$T$.

\begin{lemma}\label{lem:bad-weight}
    Fix a distribution $P$ on $\cX\times\bc{0,1}$ and write
    $\cB_P=\bc{h:\err_P(h)>1/4}$ for the set of bad hypotheses. For
    every $0\leq j\leq r$,
    \[
        \bE_{T\sim P^{m-j}}\bs{\sum_{h\in\cB_P}q(T,h)}
        \leq \br{\tfrac{15}{16}}^{r-j}.
    \]
\end{lemma}
\begin{proof}
    Fix $h\in\cB_P$ and, for $b\leq t\leq m$, let $A_t=\bE_{T\sim
            P^t}\bs{q(T,h)}$ be its expected score on a sample of size
    $t$. For $t>b$, draw $T\sim P^t$, choose a position
    uniformly in $T$ and let $(x,y)$ be the example at that
    position. Write $T'$ for the remaining $t-1$ examples.

    If $q(T,h)>0$, then $h$ makes at most $\alpha m$ mistakes on $T$.
    Since $t\geq b\geq m/2$ and $\alpha\leq 1/10$, it labels at least
    a $4/5$ fraction of $T$ correctly. On the other hand, $(x,y)$ is a
    fresh draw from $P$ conditional on $T'$, so $h$ labels it
    correctly with probability at most $3/4$. By down-stability,
    $q(T,h)\leq q(T',h)$. Thus
    \begin{equation}
        \tfrac45 A_t \leq \bE\bs{q(T,h)\one\bc{h(x)=y}} \leq \bE\bs{q(T',h)\one\bc{h(x)=y}}
        = (1-\err_P(h))A_{t-1}
        \leq \tfrac34 A_{t-1}.
    \end{equation}
    It follows that $A_t\leq(15/16)A_{t-1}$. Iterating from $b=m-r$
    to $m-j$ gives $A_{m-j}\leq(15/16)^{r-j}A_b$. Summing over
    $h\in\cB_P$ proves the claim, since $\sum_h q(T,h)\leq 1$ on
    every sample of size $b$.
\end{proof}

\begin{proof}\textbf{of~\Cref{thm:stability-sample-upper}.}
    By~\Cref{lem:score-properties}, $q$ is down-stable.
    Hence~\Cref{lem:truncated-exponential} gives privacy parameters
    $(1,8K2^{-r})$; substituting our choice of \(r\) gives
    \(\br{1,\delta}\)-DP.

    For utility, fix a $\cH$-realisable distribution $P$ and draw
    $S\sim P^n$. A uniform subsample of $S$ of size $m-j$ is then
    distributed as $P^{m-j}$. Applying~\Cref{lem:bad-weight} at each
    size and substituting our value of \(r\) gives
    \begin{align*}
        \bE_S\bs{\sum_{h\in\cB_P} W_S(h)}
         & \leq \sum_{j=0}^{r}2^{-j}\br{\frac{15}{16}}^{r-j}           \\
         & = \br{\frac{15}{16}}^{r}\sum_{j=0}^{r}\br{\frac{8}{15}}^{j}
        \leq \frac{15}{7}\br{\frac{15}{16}}^{r}
        \leq \frac{1}{16K}
    \end{align*}
    By~\Cref{lem:score-properties}, the size-$m$ term gives total
    weight at least $1/(2K)$ on every realisable $S$. Even if the zero
    predictor has population error above $1/4$, its extra weight is
    only $\eta=1/(16K)$. Thus the probability of returning a hypothesis
    with population error above $1/4$ is at most
    \[\Pr\bs{\hat h\in\cB_P}
        \leq \frac{1/16K+\bE_S\bs{\sum_{h\in\cB_P} W_S(h)}}{1/{2K}}=\frac{2K}{8K}=\frac{1}{4}.\]

    Finally, Lemma~15 of \citet{DharangutteSanyal2026}, which also
    applies to improper learners, reduces the target error to $\alpha$
    with the same privacy and failure guarantees. This increases the
    sample size by a factor of $\bigO{\alpha^{-1}\log^2(1/\alpha)}$,
    giving a learner with $O_\alpha\br{K\log(K/\delta)}$ examples.
\end{proof}

\paragraph{Independent class packings.}
A shattered set of $v$ points can be viewed as $v$ copies of
$\Thr{1}$, where the threshold on each point is chosen independently.
More generally, suppose $\cH$ realises hypothesis classes
$\cG_1,\ldots,\cG_t$ independently on disjoint parts of its domain:
for every choice of $g_i\in\cG_i$, $i\in\bs{t}$, there is a single
$h\in\cH$ agreeing with each $g_i$ on its corresponding
domain. \citet{DharangutteSanyal2026} introduced the independent class packing
(ICP) parameter to capture this property and showed that the private sample complexities of
such classes add up to lower-bound that of $\cH$. Together
with~\Cref{thm:main-characterisation}, this gives the following
corollary. See~\Cref{app:icp-parameters} for full proof.

\begin{corollary}[Independent class packings]
    \label{cor:icp}
    Fix $\alpha\leq 1/16$. Suppose $\cG_1,\ldots,\cG_t$ are nonempty
    classes on finite domains and are independently
    packable in $\cH$.
    Writing $K=\stableradius{\alpha}{\cH}$ and
    $K_i=\stableradius{\alpha}{\cG_i}$, we
    have
    \(
    K\log K\gtrsim_\alpha\sum_{i=1}^t K_i\log K_i.
    \)
\end{corollary}

\section{Stable Radius, VC Dimension and Littlestone Dimension}
\label{sec:applications}
\label{sec:dimensions-applications}

In this section, we prove~\Cref{thm:stability-dimensions} by proving
each of the three individual inequalities. Throughout, we fix
\(\alpha\leq 1/16\) and write \(K=K_\alpha\br{\cH},v=\VC\br{\cH}\) and
\(D=\ldim\br{\mathcal H}\).

\dimensionBounds*

\subsection{Lower bounds}\label{sec:stable-radius-lower}

Let \(k=K_\alpha\br{\mathcal H}<\infty\) and choose distributions
\(Q_B\) with common accurate mass at least \(1/(2k)\) on every
realisable sample \(S\). Normalising this common mass gives a
distribution \(P_S\) supported on accurate hypotheses such that
\begin{equation}
    P_S(E)\leq 2kQ_B(E)
    \label{eq:common-mass-deletion}
\end{equation} for every event \(E\) and every \(B\sim_k S\).
Assume the size of \(S\) is a multiple of \(k\).  Then divide \(S\)
into \(k\) equally sized blocks and note that deleting any one of
these blocks gives a \(k\)-neighbour of \(S\).  Using the above
inequality, we have that if an event is unlikely for a predictor that
does not see one of these blocks, its probability is bounded under
\(P_S\) as well.

\medskip

\begin{proposition}
    \label{prop:vc-lower}
    For every hypothesis class $\cH$ with $\VC\br{\cH}=v\geq 1$, we get
    \(
    K_\alpha\br{\cH}\gtrsim\frac{v}{\log v}.
    \)
\end{proposition}

\begin{proof}
    We may assume $k\leq v$, as otherwise the bound is trivial. Take
    any \(v\) shattered points and define $q=\floor{v/k}$. Partition
    the $kq$ shattered points into $k$ equal blocks. Label these
    points randomly, and write $S_i$ for the $i$th labelled block and
    $S$ for the resulting sample. Draw $h\sim P_S$ and choose
    $i\in\bs{k}$ uniformly. Since $h$ has average error at most
    $\alpha$ across the $k$ blocks, Markov's inequality gives
    \[
        \begin{aligned}
            1-4\alpha
             & \leq \Pr_{S,i,h\sim P_S}\bs{\err_{S_i}\br{h}\leq 1/4}    \leq 2k\Pr_{S,i,h\sim Q_{S\setminus S_i}}\bs{\err_{S_i}\br{h}\leq 1/4}\leq 2ke^{-q/8}.
        \end{aligned}
    \]
    Here the second inequality uses~\Cref{eq:common-mass-deletion} and
    the last follows from Hoeffding's inequality. Since $\alpha\leq
        1/16$, we obtain $q=\bigO{\log k}$ and hence $v=\bigO{k\log k}$,
    which proves the claim.
\end{proof}

\begin{theorem}
    \label{thm:ldim-lower}
    Let $\Thr{N}$ be the class of thresholds on $[N]$, then
    \(
    K_\alpha\br{\Thr{N}}\gtrsim \logstar N.
    \)
    More generally, for all $\cH$ with \(\ldim\br{\cH}=D\),
    \(
    K_\alpha\br{\cH}\gtrsim \logstar D.
    \)
\end{theorem}

\begin{proof}
    Consider the binary search tree for thresholds on
    $[N]$~(\Cref{fig:blocks}). Starting at the root, follow a random
    path by choosing each successive label randomly. Every such path
    is consistent with a threshold but any predictor fixed before the
    path makes a mistake with probability $1/2$ at each step. Thus,
    the probability that it makes at most $q/4$ mistakes on $q$
    consecutive examples is at most $e^{-q/8}$.

    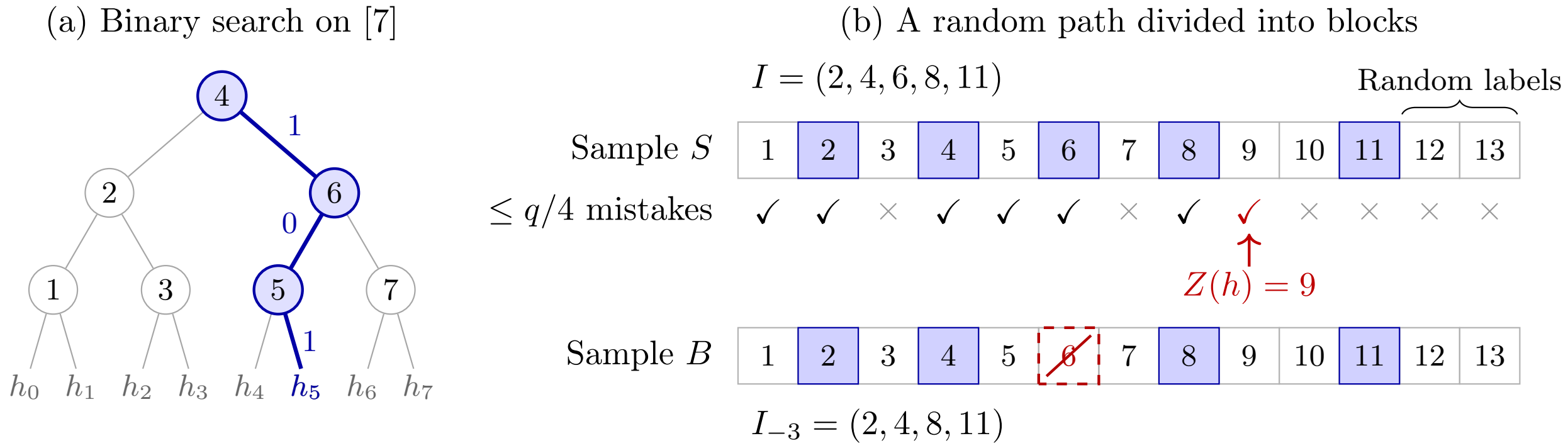
\begin{figure}[t]
        \centering
        \resizebox{\linewidth}{!}{\begin{tikzpicture}[font=\small,
                    query/.style={circle,draw=gray!70,inner sep=0pt,minimum size=5mm,font=\footnotesize},
                    leaf/.style={inner sep=1.5pt,font=\footnotesize,gray!80!black},
                    onpath/.style={draw=blue!65!black,fill=blue!12,thick},
                    taken/.style={blue!65!black,very thick}]
                \node at (2.03,0.75) {(a) Binary search on $[7]$};
                \foreach \x/\y/\v in {2.03/0/4,0.87/-1/2,3.19/-1/6,0.29/-2/1,1.45/-2/3,2.61/-2/5,3.77/-2/7} \node[query] (q\v) at (\x,\y) {$\v$};
                \foreach \z in {0,...,7} \node[leaf] (h\z) at (0.58*\z,-3) {$h_{\z}$};
                \foreach \a/\b in {q4/q2,q2/q1,q2/q3,q6/q7,q1/h0,q1/h1,q3/h2,q3/h3,q5/h4,q7/h6,q7/h7} \draw[gray!70] (\a) -- (\b);
                \node[query,onpath] at (q4) {$4$}; \node[query,onpath] at (q6) {$6$}; \node[query,onpath] at (q5) {$5$};
                \node[leaf,blue!65!black] at (h5) {$h_5$};
                \begin{scope}[every node/.style={font=\footnotesize,inner sep=2pt}]
                    \draw[taken] (q4) -- node[above right]{$1$} (q6);
                    \draw[taken] (q6) -- node[above left]{$0$} (q5);
                    \draw[taken] (q5) -- node[right]{$1$} (h5);
                \end{scope}
                \begin{scope}[shift={(7.35,-0.85)},x=0.62cm]

                    \node at (6.5,1.60)
                    {(b) A random path divided into blocks};

                    \node[anchor=west] at (0,1.02)
                    {$I=(2,4,6,8,11)$};

                    \foreach \i in {1,...,13}
                    \draw[gray!60] (\i-1,0) rectangle (\i,0.58);

                    \foreach \i in {2,4,6,8,11}
                    \draw[fill=blue!18,draw=blue!65!black]
                    (\i-1,0) rectangle (\i,0.58);

                    \foreach \i in {1,...,13}
                    \node[font=\footnotesize] at (\i-0.5,0.29)
                    {$\i$};

                    \node[anchor=east] at (-0.2,0.29) {Sample $S$};

                    \draw[decorate,decoration={brace,amplitude=4pt}]
                    (11.04,0.66) -- (12.96,0.66);

                    \node[font=\footnotesize] at (12,1.02)
                    {Random labels};

                    \foreach \i in {1,2,4,5,6,8}
                    \node at (\i-0.5,-0.34) {$\checkmark$};

                    \foreach \i in {3,7,10,11,12,13}
                    \node[gray!80] at (\i-0.5,-0.34)
                    {$\times$};

                    \node[red!75!black] at (8.5,-0.34)
                    {$\checkmark$};

                    \node[anchor=east] at (-0.2,-0.34)
                    {$\leq q/4$ mistakes};

                    \draw[red!75!black,->,thick]
                    (8.5,-0.91) -- (8.5,-0.57);

                    \node[red!75!black] at (8.5,-1.12)
                    {$Z(h)=9$};

                    \foreach \i in {1,...,13}
                    \draw[gray!60] (\i-1,-2.12)
                    rectangle (\i,-1.54);

                    \foreach \i in {2,4,8,11}
                    \draw[fill=blue!18,draw=blue!65!black]
                    (\i-1,-2.12) rectangle (\i,-1.54);

                    \foreach \i in {1,...,5,7,8,...,13}
                    \node[font=\footnotesize] at (\i-0.5,-1.83)
                    {$\i$};

                    \draw[red!70!black,dashed,thick]
                    (5,-2.12) rectangle (6,-1.54);

                    \node[red!70!black,font=\footnotesize]
                    at (5.5,-1.83) {$6$};

                    \draw[red!70!black,thick]
                    (5.13,-2.04) -- (5.87,-1.62);

                    \node[anchor=east] at (-0.2,-1.83)
                    {Sample $B$};

                    \node[anchor=west] at (0,-2.55)
                    {$I_{-3}=(2,4,8,11)$};

                \end{scope}
            \end{tikzpicture}}
        \caption{
            (a) The binary search tree for thresholds on $[7]$.
            The highlighted path gives the examples $(4,1),(6,0),(5,1)$,
            consistent with $h_5$. Observe that the query $6$ reveals
            the label of $4$.
            (b) A random path divided into $13$ blocks of $q$ examples
            each. The shaded blocks form the sample $S$. A tick marks
            a block on which $h$ makes at most $q/4$ mistakes. The
            last such block is numbered $9$, which is an interior
            point of $I$, although $9\notin I$. Deleting $6$ from
            $I$ removes the block $S_6$ from $S$, giving a
            $k$-neighbour $B$.
        }
        \label{fig:blocks}
    \end{figure}

    Let $S$ be the sample consisting of all the examples on the path.
    Divide $S$ into $k$ equally sized blocks and obtain $B\sim_k S$ by
    deleting one of the blocks. We would like to argue that a
    predictor drawn from $Q_B$ is unlikely to do well on the deleted
    block and then apply~\Cref{eq:common-mass-deletion}. The
    difficulty is that the examples appearing later on the path may
    reveal the labels of earlier examples. For instance, in binary
    search, the second query alone tells us the label of the first,
    depending on whether it lies to the left or to the right of the
    first query.

    However, a predictor is unlikely to do well on a block that
    appears after the last example it has seen.
    Following~\citet{FioravantiEtAl2024}, we use this observation to
    solve the \emph{interior point problem}: given $k$ integers
    $i_1\leq\cdots\leq i_k$, return an integer between $i_1$ and
    $i_k$. Their idea is to give the learner the examples at positions
    $i_1,i_2,\ldots,i_k$ on the path and search for the last interval
    of consecutive examples on which the learner does well.  By the
    above observation, this interval is unlikely to lie after position
    $i_k$. However, their main difficulty is to still show that there
    is indeed such an interval between positions $i_1$ and $i_k$ as
    the learner could be accurate on all the \(k\) seen examples and
    behave randomly in between them. To address this, they use a
    Ramsey theorem for trees in a flavour similar
    to~\citet{AlonEtAl2022}.

    \Neighbourstability allows us to avoid using a Ramsey theorem. As
    our argument only requires the existence of a shattered tree, we
    directly formalise this argument for an arbitrary hypothesis class
    $\cH$ of Littlestone dimension $D$ instead of specifically
    focusing on thresholds. Let $k=K_\alpha\br{\cH}$ and consider a
    shattered tree of depth $D$. Take $M=\lfloor\sqrt D\rfloor$ to be
    the total number of blocks and $q=\lceil8\log(4M)\rceil$ be the
    size of each block, so that $Mq\leq D$ for sufficiently large $D$.
    Then, similar to thresholds follow a uniformly random path for
    $Mq$ steps and divide it into $M$ consecutive blocks
    $S_1,\ldots,S_M$ of $q$ examples each. We then form our dataset
    \(S\) by taking a set of indices $1\leq i_1\leq\cdots\leq i_k\leq
        M$ and taking the union of \(S_{i_1},\ldots, S_{i_k}\). As before,
    sample $h\sim P_S$ and return the position of the last block on
    the entire path on which $h$ makes at most $q/4$ mistakes, i.e.,
    \[
        Z(h)=\max\bc{j\in\bs{M}:\err_{S_j}\br{h}\leq 1/4},
    \]
    and $Z(h)=1$ if there is no such block. Since $h$ makes at most $\alpha kq$ mistakes on $S$, there
    must be a block in $S$ on which it makes at most
    $\alpha q\leq q/4$ mistakes. Hence $Z(h)\geq i_1$. On the
    other hand, conditional on the path up to the end of block
    $S_{i_k}$ and the choice of $h$, the subsequent labels are random.
    Thus, by the same argument as for thresholds,
    \[
        \Pr[Z(h)>i_k]
        \leq \sum_{j>i_k}
        \Pr[\operatorname{err}_{S_j}(h)\leq 1/4]
        \leq Me^{-q/8}\leq \frac14.
    \]
    Thus, with probability at least $3/4$, $Z(h)$ is an interior point of $I$. Observe that deleting one integer from $I$ removes exactly a $1/k$ fraction of the examples in $S$. Now create a neighbouring input $I_{-j}$ by deleting $i_j$ from $I$. Given $I_{-j}$, we can generate a random path as before and form the $k$-neighbour $B$ by deleting $S_{i_j}$. By~\Cref{eq:common-mass-deletion}, for every $E\subseteq[M]$,
    \[
        \Pr_{h\sim P_S}[Z(h)\in E]\leq 2k\Pr_{h\sim Q_B}[Z(h)\in E].
    \]
    The same inequality holds when we include the randomness of the
    path on both sides. Let $\cM(I)$ be the algorithm that sorts
    $I\in[M]^k$, draws the path and returns $Z(h)$ for $h\sim P_S$.
    Since the distribution of $Z(h)$ on the right hand side depends
    only on $I_{-j}$, it is the output distribution of an algorithm
    $\cM'(I_{-j})$. We have thus shown that $\cM(I)$ is an interior
    point of $I$ with probability at least $3/4$ for every
    $I\in[M]^k$, and that $\cM$ and $\cM'$ satisfy~\Cref{eq:del},
    i.e., deleting an integer from $I$ lowers the probability of every
    output by a factor of at most $2k$.  These are the two conditions
    of~\Cref{lem:ip} which then gives \(\logstar M\lesssim k\).  The
    result follows since $M=\lfloor\sqrt D\rfloor$ and
    $\ldim\br{\Thr{N}}=\lfloor\log_2(N+1)\rfloor$.
\end{proof}

\subsection{Upper bounds}\label{sec:applications-upper}

\begin{theorem}\label{thm:littlestone-upper} For every $\cH$ with
    $\ldim\br{\cH}<\infty$, for every $0<\alpha\leq 1/16$, we have
    $\stableradius{\alpha}{\cH}=O(D/\alpha)$.
\end{theorem}

\noindent To show that $\stableradius{\alpha}{\cH}\leq k$, we seek an
integer $k$ and a family of distributions $(Q_B)$ such that, for every
realisable dataset $S$, the distributions $Q_B$ with $B\sim_k S$ share
mass at least $1/k$ on predictors accurate on $S$. In~\Cref{sec:lower-bounds}, these distributions were given by a
learner, but here we have more freedom as we only need to show their
existence.

The idea is to draw a list $T$ of examples from $B$ and to output a
predictor $h$ that labels all of them correctly. We want $T$ to
contain enough examples for $h$ to be accurate on $S$. We would also
like $T$ to be short, so that the same list can occur in many
neighbours of $S$. To compare the neighbours, we start with draws from
$S$. For a list $T$ of fixed length, drawing uniformly from $B$ is the
same as drawing from $S$ and conditioning on every draw lying in $B$.
We assign a weight to every pair $(T,h)$, where $T$ is a list of at
most $\ell$ examples from $S$ and $h$ is consistent with $T$, and draw
a pair with probability proportional to its weight. For each neighbour
$B$, let $Q_B$ be the distribution of $h$ conditional on all examples
in $T$ lying in $B$. We choose the weights so that $Q_B$ depends only
on $B$ and not on $S$. This gives us one distribution $Q_B$ for every
dataset $B$.  For each accurate $h$, let $B_h$ be its worst-case
neighbour, i.e., the neighbour that minimises $Q_B(h)$.  Then
\begin{equation}\label{eq:common}
    \sum_{h:\,\err_S(h)\leq\alpha}\ \min_{B\sim_k S}Q_B(h)
    \;\geq\; \Pr\bs{\err_S(h)\leq\alpha,\; T\subseteq B_h}.
\end{equation}

Hence it suffices to show that, with probability at least $1/k$, the
predictor $h$ is accurate and all examples in $T$ lie in $B_h$.  As
$B_h$ depends on $h$, which in turn depends on $T$, the neighbouring
dataset $B_h$ could be missing exactly the examples in $T$ that made
us choose $h$. To bound the probability that this happens, delete one
draw from $T$ and call the shorter list $T'$. Suppose that the pair
$(T',h)$ also has positive weight. We can now fix $T'$ and $h$, and
hence $B_h$, before asking which example was deleted. Only $|S|/k$
positions in $S$ lie outside $B_h$. Our choice of weights ensures that
inserting one of these positions contributes, in total, at most
$O(1/k)$ times the weight of $(T',h)$. As in~\Cref{sec:lower-bounds},
we apply this argument to one example in $T$ at a time. It only fails
if $(T,h)$ has positive weight but $(T',h)$ does not. In this case, we
say that $h$ is lost and it suffices to choose the weights such that
lost predictors account for a small fraction of the total weight.
To choose the weights, we use the rank and the witness sets
of~\citet{moran2026}.  Roughly, the rank of a predictor measures how
rich the class $\cH$ remains after we fix the labels of the predictor
on a few points. For each list $T$, these notions allow us to select a
small number of consistent predictors, and we give positive weight
only to these. If $h$ is lost when we delete a draw, it is still
consistent with $T'$. We can charge its weight to a predictor of
higher rank selected for $T'$. The witness sets bound how many lost
predictors of each rank can be charged to the same predictor. We can
therefore choose the weights to increase with rank so that each
predictor is charged only a small fraction of its own weight. Taking
the maximum list length $\ell$ of order $(D/\alpha)\log k$ gives an
accurate predictor with constant probability. When $k$ is a large
multiple of $D/\alpha$, the probability that $h$ is accurate and all
draws in $T$ lie in $B_h$ is at least $1/k$.  By~\eqref{eq:common},
this proves the upper bound.  Detailed proof is in
Appendix~\ref{app:ldim-radius}.\looseness-1

\subsection*{Discussion and Open questions}
In this work, we provided the first complexity parameter for hypothesis
classes that tightly characterises the sample complexity of approximate
private PAC learning. Surprisingly, this parameter can be viewed as an
extension of the probabilistic representation dimension
of~\citet{BeimelNS19}, which was known to exactly characterise
pure DP PAC learning. The main difference is that the distribution
\(Q\) in pure DP is independent of the dataset and only depends on the
hypothesis class, whereas in \starad, we need a mechanism to compute
this distribution for every \(k\)-neighbour of the dataset. We think
it is an interesting open question to understand the computational
aspects of this problem and propose efficient algorithms for computing
the score function.

~\Cref{thm:stable-radius-interpolation} also
shows that this parameter is genuinely different from VC and
Littlestone dimension. We expect that an extension of this result can
also be used to characterise replicability. However, it is an
interesting open question to understand whether there are other
problems in learning theory, especially related to stability, where
this parameter might be useful.

Finally, we are also excited to discover novel ways of evaluating
\starad for complex hypothesis classes so that we can exactly
understand the costs of private PAC learning for interesting
hypothesis classes. We hope this will allow us to close several gaps
present in the literature between upper and lower bounds in private
sample complexities.

\subsection*{AI Disclosure}
The initial versions of this result held the main idea, though in a
very different form and structure. They came from mixing our prior
results on special cases, repeated conversations with ChatGPT 6 Astra,
and human thinking. The final version is a substantially different
result that came from our work in connecting the initial results to
representation dimension and results on down stability and truncated
exponential mechanism. We wrote the text largely ourselves with help
from ChatGPT 6.2 in checking proofs, drawing tikzs, as well as reading
prior works. Authors take responsibility for correctness.

\bibliographystyle{plainnat}
\bibliography{references}

\clearpage
\appendix
\section{Related Work}
\label{app:related-work}

For thresholds on an ordered domain of size $N$, \citet{AlonEtAl2022}
proved that improper private learning requires $\Om{\logstar N}$
examples. Using a quantitative form of Shelah's bound, they derive an
$\Om{\logstar D}$ lower bound for a class of Littlestone dimension $D$.
For general classes, \citet{BunLivniMoran2020} first showed that online
learnability implies learnability under approximate DP. However, their
sample complexity scaled doubly exponentially in $D$.
\citet{GhaziEtAl2021} gave a learner using $\softO{D^6}$ examples,
\citet{Lyu2025} improved this to $\softO{D^5}$, and \citet{moran2026}
recently obtained $\bigO{D\log D}$. We recover their upper bound and
improve the dependence on $D$ in the general lower bound by a factor
of $\log\br{\logstar D}$.

In their COLT open problem, \citet{NissimStemmerTsfadia2026} asked for
a combinatorial characterisation of private sample complexity.
\citet{DharangutteSanyal2026} showed that the VC and Littlestone
dimensions together do not determine the private sample complexity of
a class. They introduced independent class packings and showed that
the private sample complexities of classes that can be independently
packed into $\cH$ add up to lower-bound that of $\cH$. However, applying
their bound requires knowing the private sample complexities of the
packed classes. \citet{StemmerTsfadia2026} subsequently showed that
even classes of VC dimension two can require $\Om{D\log D}$ examples.
We use the constructions of both these works to
prove~\Cref{thm:stable-radius-interpolation}.

For pure differential privacy, \citet{BeimelNS19} introduced
probabilistic representations and showed that $\prdim$ characterises
the sample complexity of pure-private learning. \citet{FeldmanXiao2014}
related representation dimension to randomised one-way communication
complexity. \citet{ChenEtAl2024} introduced the fractional covering
number for general decision problems, which, in our setting, is
precisely $\nstab{1}{\cH}{\alpha}$. \citet{ChenRakhlin2025} relate
its logarithm to the representation dimension for proper learning.
For zero error and datasets of a fixed size, the same quantity is the
fractional chromatic number of the contradiction graph
of~\citet{AlonEtAl2024}, which connects two realisable datasets if they
label some point differently.

\citet{BunLivniMoran2020} introduced \emph{global stability} to prove
that every class of finite Littlestone dimension is privately learnable.
A learner is globally stable if, for every realisable distribution $P$,
there exists a hypothesis $h$ that the learner outputs with probability
at least $\eta$ over an i.i.d. sample drawn from $P$. In
\neighbourstability, we fix a realisable dataset $S$ and consider the
probability mass shared by the output distributions on all its
$k$-neighbours. Further, this common mass can be distributed over
several accurate hypotheses.

\section{Pure DP PAC Learning}
\label{app:pure-dp}

\begin{definition}[Probabilistic representation]
Let $\cH\subseteq\bc{0,1}^{\cX}$. A random nonempty finite set $V$ of binary predictors is an
$(\alpha,\beta)$-representation of $\cH$ if, for every $\cH$-realisable
distribution $P$, with probability at least $1-\beta$ over $V$ there
is an $h\in V$ with $\err_P(h)\leq\alpha$.
\end{definition}

\noindent Following \citet{BeimelNS19}, we define the probabilistic
representation dimension $\prdim(\cH)$ as the least $\log M$ for which $\cH$ has a $(1/4,1/4)$-representation of size at most $M$ in every
draw.
The following proposition shows that $\log\nstab{1}{\cH}{1/4}$ and $\prdim(\cH)$ agree up to an additive constant, which implies that~\Cref{eq:lambda:pr-dim}
is an equivalent formulation of the $\prdim$.

\begin{proposition}\label{prop:prdim}
    Every binary hypothesis class $\cH$ satisfies
    $\log\nstab{1}{\cH}{1/4}=\prdim(\cH)\pm\bigO{1}$.
\end{proposition}
\begin{proof}
Let $\log M=\prdim(\cH)$. Draw a $(1/4,1/4)$-representation $V$ with at
most $M$ hypotheses and choose one of its members uniformly. On any
realisable sample $S$, apply the representation guarantee to the
empirical distribution of $S$. With probability at least $3/4$, the set
$V$ contains a hypothesis with error at most $1/4$, so the chosen
hypothesis has error at most $1/4$ with probability at least $3/(4M)$.
By~\Cref{eq:lambda:pr-dim}, this gives
$\log\nstab{1}{\cH}{1/4}\leq\prdim(\cH)+\log(4/3)$.

Conversely, suppose a draw from $Q$ has empirical error at most $1/4$
with probability at least $p>0$ on every realisable sample. We first
show that the same guarantee holds for population error under any
realisable distribution $P$. Fix such a distribution $P$ and draw
$S\sim P^n$ independently of $h\sim Q$. Since the guarantee holds for
every realisable sample $S$, we have
\begin{align*}
    p
    &\leq \Pr_{S,h}\left[\err_S(h)\leq 1/4\right]
    \leq \Pr_{h\sim Q}\left[\err_P(h)\leq 1/4\right]
    + \Pr_{S,h}\left[\err_S(h)\leq 1/4,\ \err_P(h)>1/4\right].
\end{align*}
For each fixed $h$ with $\err_P(h)>1/4$, the probability that
$\err_S(h)\leq 1/4$ tends to zero as $n$ tends to infinity, since
$\err_S(h)$ converges to $\err_P(h)$. Integrating over $Q$, the expected mass of such hypotheses that pass the empirical test also tends to zero.
Thus, $\Pr_{h\sim Q}\left[\err_P(h)\leq 1/4\right]\geq p$.
Now, let $V$ be the set obtained by drawing $M=\ceil{\log(4)/p}$
independent predictors from $Q$. For every realisable distribution $P$,
the probability that none of these predictors has population error at most $1/4$ is at most $(1-p)^M \leq e^{-pM}\leq 1/4$.
Hence, $V$ is a $(1/4,1/4)$-probabilistic representation of $\cH$ of
size at most $M$, giving
$\prdim(\cH)\leq \log M=\log(1/p)+\bigO{1}$.
Taking $p$ arbitrarily close to $1/\nstab{1}{\cH}{1/4}$ and combining
the two directions gives
\[
    \log\nstab{1}{\cH}{1/4}=\prdim(\cH)\pm\bigO{1}.
\]
\end{proof}

\paragraph{PAC upper bound via exponential mechanism}
The following lemma is the standard guarantee of the exponential mechanism applied to selection of predictors.

\begin{lemma}[Exponential mechanism, {\citet{McSherryT07}}]\label{lem:exponential-mechanism}
    Let $\cC$ be a finite set of predictors, and let $s(S,h)$ be a score
    that changes by at most $\Delta$ when one example of $S$ is replaced.
    On input $S$, the exponential mechanism outputs $\hat h\in\cC$ with
    probability proportional to $\exp\br{\epsilon s(S,\hat h)/(2\Delta)}$.
    It is $(\epsilon,0)$-DP, and, for every $S$ and $t>0$, with
    $\mathrm{OPT}=\max_{h\in\cC}s(S,h)$,
    \[
        \Pr\bs{s(S,\hat h)\leq\mathrm{OPT}
            -\frac{2\Delta}{\epsilon}\br{\log|\cC|+t}}\leq e^{-t}.
    \]
\end{lemma}

\noindent The next lemma bounds the number of examples needed for learning under
pure DP in terms of $\log\nstab{1}{\cH}{\alpha/4}$. The learner is the exponential mechanism with the base distribution $Q$
from~\Cref{eq:lambda:pr-dim} and score $-n\err_S(h)$.

\begin{lemma}[Pure-DP PAC upper bound]\label{lem:pure-pac-upper}
    Fix $0<\alpha,\beta\leq 1/4$ and $0<\epsilon\leq 1$. A binary
    hypothesis class $\cH$ admits an $(\epsilon,0)$-DP,
    $(\alpha,\beta)$-PAC learner on $n$ examples whenever
    \begin{equation}\label{eq:pure-pac-upper}
        n \geq \frac{8}{\alpha\epsilon}
        \log\br{\frac{2\nstab{1}{\cH}{\alpha/4}}{\beta}}.
    \end{equation}
\end{lemma}
\begin{proof}
By~\Cref{eq:lambda:pr-dim}, there is a fixed distribution $Q$ that gives
mass at least $p=1/(2\nstab{1}{\cH}{\alpha/4})$ to predictors of
empirical error at most $\alpha/4$ on every realisable sample. We run the
exponential mechanism with score $-n\err_S(h)$ and with base distribution
$Q$ in place of the finite set $\cC$, i.e., $\hat h$ has density
proportional to $e^{-\epsilon n\err_S(h)/2}$ with respect to $Q$.
Replacing one example changes $n\err_S(h)$ by at most one, and hence this
weight and the normalising constant each by a factor of at most
$e^{\epsilon/2}$. The learner is therefore $(\epsilon,0)$-DP.

The guarantee on the score in~\Cref{lem:exponential-mechanism} changes
accordingly, with the mass $p$ in place of $1/|\cC|$. We prove it directly
for the population error, in expectation over $S$. On every realisable
$S$, the normalising constant is at least $p e^{-\epsilon n\alpha/8}$. Fix
a $\cH$-realisable distribution $P$. For a predictor $h$ of population
error $u>\alpha$, the number of mistakes on $S\sim P^n$ is binomial, so
\[
    \bE_S e^{-\epsilon n\err_S(h)/2}
    = (1-u+u e^{-\epsilon/2})^n
    \leq e^{-\epsilon n\alpha/4},
\]
as $1-e^{-\epsilon/2}\geq\epsilon/4$ for $0<\epsilon\leq 1$.
Integrating over these predictors under $Q$ and dividing by the lower
bound on the normalising constant gives
$\Pr_{S,\hat h}\bs{\err_P(\hat h)>\alpha}
\leq e^{-\epsilon n\alpha/8}/p\leq\beta$.
\end{proof}

Next, we show that averaging a score over random
subsamples gives pure DP if the score is down-stable on all sizes upto
the empty dataset.

\begin{lemma}[Pure DP via subsampling]\label{lem:down-stable-sensitivity}
    Fix $\epsilon>0$ and let $s$ be a score that is down-stable
    (\Cref{def:down-stable-score}) on sizes $0,\ldots,n$ with
    $\sum_h s(\varnothing,h)>0$. Given a dataset $S$ of size
    $n$, delete each example independently with probability
    $e^{-\epsilon/2}$ to form $T$, and set $w_S(h)=\bE_T\bs{s(T,h)}$.
    Sampling $\hat h$ proportionally to $w_S(h)$ is $(\epsilon,0)$-DP.
\end{lemma}
\begin{proof}
Fix neighbouring datasets $S,S'$ of size $n$ differing at one position.
Apply the same independent deletion to their common $n-1$ positions to
obtain $U$, and set $A(h)=\bE_U\bs{s(U,h)}$. For each $h$, if the
differing position is deleted (probability $e^{-\epsilon/2}$), the score
is $s(U,h)$. If it is retained, monotonicity gives a score in
$[0,s(U,h)]$. Hence
\[
    e^{-\epsilon/2}A(h)\leq w_S(h),\,w_{S'}(h)\leq A(h),
\]
so $w_S(h)\leq e^{\epsilon/2}w_{S'}(h)$ and symmetrically
$w_{S'}(h)\leq e^{\epsilon/2}w_S(h)$ for every $h$. Summing over all $h$
gives the same bounds for the normalising constants $Z_S=\sum_h w_S(h)$
and $Z_{S'}=\sum_h w_{S'}(h)$, which are positive because $T=\varnothing$
occurs with positive probability and finite because
$\sum_h s(T,h)\leq 1$ for every $T$.
Therefore, for every event $E$,
\[
    \Pr\bs{\hat h\in E\mid S}
    =\frac{\sum_{h\in E}w_S(h)}{Z_S}
    \leq e^{\epsilon}\frac{\sum_{h\in E}w_{S'}(h)}{Z_{S'}}
    =e^{\epsilon}\Pr\bs{\hat h\in E\mid S'}.
\]
\end{proof}

\section{Properties and applications of the stable radius}
\label{app:applications}

\subsection{Basic properties}
\label{app:stable-radius-properties}

\begin{proof}\textbf{of~\Cref{lem:stable-radius-one}.}
    \emph{Monotonicity.}
    We show that any algorithm for $k$-neighbours gives an algorithm
    for $j$-neighbours with at least the same common mass on accurate
    hypotheses. Suppose $j>k$. Given $B\sim_j S$, recover $n=|S|$
    from $|B|=(1-1/j)n$. Repeat every example of $B$ exactly $k$
    times and retain the first $(k-1)n$ examples in a fixed order.
    This is possible since $k|B|\geq(k-1)n$.

    The resulting dataset is a $k$-neighbour of the dataset obtained
    by repeating every example of $S$ exactly $k$ times. As repeating
    every example preserves the empirical error of every hypothesis,
    applying the original algorithm to the retained dataset gives the
    claim.

    \emph{Unions.}
    Every sample realisable by either class is realisable by their
    union, which gives the lower bound. Let $a=\stableradius{\alpha}{\cF}$
    and $b=\stableradius{\alpha}{\cG}$. It suffices to consider finite
    $a,b$. Put $j=a+b$. By monotonicity, for every $\eta>0$, there
    exist algorithms for $j$-neighbours of the two classes with common
    accurate mass at least $1/a-\eta$ and $1/b-\eta$, respectively.
    Use the first algorithm with probability $a/j$ and the second
    with probability $b/j$. On any $\cF$-realisable sample the first
    algorithm alone gives common accurate mass at least
    $(a/j)(1/a-\eta)\geq 1/j-\eta$. The same bound holds on a
    $\cG$-realisable sample. Letting $\eta$ tend to zero gives the
    upper bound. Finally, a singleton class has radius one.
\end{proof}

\subsection{Interpolation at fixed VC and Littlestone dimensions}
\label{sec:radius-interpolation}

\begin{proof}\textbf{of~\Cref{thm:stable-radius-interpolation}.}
    We construct two classes $\cE\subseteq\cF$, both with VC dimension $v$
    and Littlestone dimension $D$, such that
    \[
        \stableradius{\alpha}{\cE}\lesssim_\alpha
        \max\bc{\frac{v}{\log v},(\logstar D)\log\br{\logstar D}}
        \qquad\text{and}\qquad
        \stableradius{\alpha}{\cF}\gtrsim_\alpha D.
    \]
    By increasing $C_\alpha$ in the statement of the theorem, we may
    assume that $D$ is sufficiently large.

    For the smaller class, we use the union class of
    \citet{DharangutteSanyal2026}. Let $\cC$ be the class of all labellings
    of a set $A$ of $v$ points and let $\cT$ be the class of thresholds on
    $B=[2^D-1]$. Take $A$ and $B$ to be disjoint and let
    $\cE=\cC\cup\cT$, extending each hypothesis by zero outside its domain.
    See Section~3 of \citet{DharangutteSanyal2026} for more details.

    To construct the larger class, we apply Theorem~1.1 of
    \citet{StemmerTsfadia2026} with $L=D-1$. They give a finite class $\cS$
    of VC dimension at most two and Littlestone dimension at most $D-1$
    for which every $(1,1/(2n^{1.1}))$-DP, $(1/10,1/10)$-PAC learner
    requires $\Om{D\log D}$ examples.

    We may assume that $\mathcal S$ contains the zero predictor by the following argument.
    Fix $h_0\in\mathcal S$ and, for every hypothesis in
    $\mathcal S$, flip its label at each point $x$ for which $h_0(x)=1$.
    Thus $h_0$ is a zero predictor. These flips preserve the
    VC dimension, since they simply permute the labellings of any fixed
    set, and the Littlestone dimension, since we can swap the two branches
    at every node querying such a point. They also preserve private sample
    complexity, since we can learn the original class by applying the same
    flips to the training labels before running a learner for the modified
    class and undoing them on its predictions. This preserves both privacy
    and error.

    Let $Z$ be the domain of $\cS$, disjoint from $A\cup B$. We extend
    every hypothesis in $\cE$ by zero on $Z$ and every hypothesis in
    $\cS$ by zero on $A\cup B$. Thus, $\cF=\cE\cup\cS$ is a class on
    $A\cup B\cup Z$, as illustrated in~\Cref{fig:interpolation-classes}.

    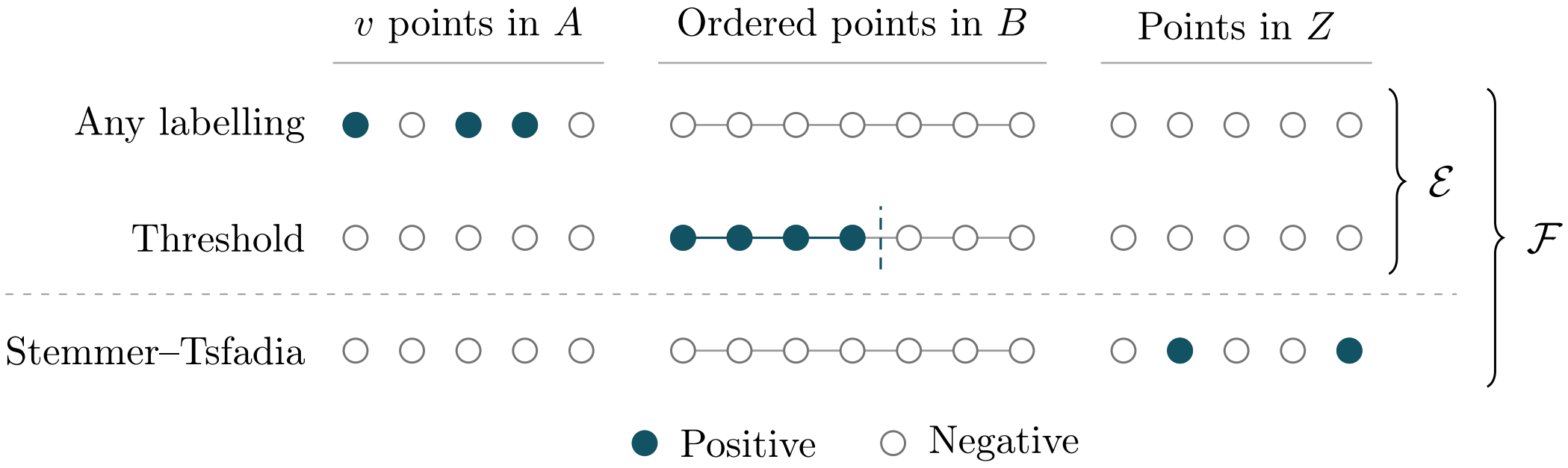
\begin{figure}[htbp]
        \centering
        \begin{tikzpicture}[font=\small,x=1cm,y=1cm,
            negative/.style={draw=black!54,fill=white,line width=.56pt},
            positive/.style={draw=interpInk,fill=interpInk,line width=.56pt},
            span/.style={decorate,decoration={brace,amplitude=4pt},line width=.56pt}]
          \definecolor{interpInk}{HTML}{115263}
          \node at (1,2.88) {$v$ points in $A$};
          \node at (4.4,2.88) {Ordered points in $B$};
          \node at (7.8,2.88) {Points in $Z$};
          \foreach \x/\w in {1/1.2,4.4/1.72,7.8/1.2}
            \draw[black!32,line width=.5pt] (\x-\w,2.55) -- (\x+\w,2.55);
          \foreach \y/\name in {2/Any labelling,1/Threshold,0/Stemmer--Tsfadia}
             \node[anchor=east] at (-.31,\y) {\name};
          \foreach \y in {2,1,0}{
            \foreach \x in {0,.5,...,2}
              \draw[negative] (\x,\y) circle (3pt);
            \draw[black!40,line width=.5pt] (2.9,\y) -- (5.9,\y);
            \foreach \x in {2.9,3.4,...,5.9}
              \draw[negative] (\x,\y) circle (3pt);
            \foreach \x in {6.8,7.3,...,8.8}
              \draw[negative] (\x,\y) circle (3pt);
          }
          \foreach \x in {0,1,1.5} \draw[positive] (\x,2) circle (3pt);
          \draw[interpInk,semithick] (2.9,1) -- (4.4,1);
          \foreach \x in {2.9,3.4,3.9,4.4}
             \draw[positive] (\x,1) circle (3pt);
          \draw[interpInk,densely dashed,semithick] (4.65,.72) -- (4.65,1.28);
          \foreach \x in {7.3,8.8} \draw[positive] (\x,0) circle (3pt);
          \draw[span] (9.15,2.32) -- (9.15,.68)
            node[midway,right=6pt,font=\normalsize] {$\mathcal E$};
          \draw[span] (10.02,2.32) -- (10.02,-.32)
            node[midway,right=6pt,font=\normalsize] {$\mathcal F$};
          \draw[black!38,dash pattern=on 2pt off 2.5pt] (-3.1,.5) -- (9.75,.5);
          \draw[positive] (2.56,-.82) circle (3pt) node[right=5pt] {Positive};
          \draw[negative] (4.76,-.82) circle (3pt) node[right=5pt] {Negative};
        \end{tikzpicture}
        \caption{Each row illustrates one hypothesis on the same three sets
        of points. The first two families form $\cE$. Adding the hypotheses
        of $\cS$ one at a time gives $\cF$. Each hypothesis can label points
        positive in at most one of $A$, $B$ and $Z$.}
        \label{fig:interpolation-classes}
    \end{figure}

    \noindent\textbf{Claim 1.} \emph{Every class $\cH$ satisfying
    $\cE\subseteq\cH\subseteq\cF$ has VC dimension $v$ and Littlestone
    dimension $D$.}

    \medskip
    \noindent\emph{Stable radius of $\cE$.}
    By~\Cref{lem:stable-radius-one}, it suffices to bound the stable radii
    of $\cC$ and $\cT$ separately. We do so indirectly by applying
    \Cref{thm:stability-sample-lower} to known upper bounds on their
    private sample complexities. A direct combinatorial argument is also
    possible, but the calculations are more tedious, particularly for
    thresholds. We leave it as an exercise for the reader.

    For $\cC$, the uniform distribution over its $2^v$ hypotheses assigns
    probability at least $2^{-v}$ to a consistent hypothesis on every
    realisable sample. Thus $\nstab{1}{\cC}{\alpha/4}\leq 2^v$ and
    \Cref{lem:pure-pac-upper} gives $\mprivsymbol\br{\cC;\alpha}\lesssim_\alpha v$.
    By~\Cref{thm:stability-sample-lower},
    $\stableradius{\alpha}{\cC}\lesssim_\alpha v/\log v$.

    For $\cT$, we map all points outside $B$ to a single additional point
    to the right of $B$, labelled zero. The private threshold learner of
    \citet{CohenEtAl2023}, as stated in Lemma~19 of
    \citet{DharangutteSanyal2026}, gives
    \[
        \mprivsymbol\br{\cT;\alpha}
        \lesssim_\alpha (\logstar D)\log^2\br{\logstar D}.
    \]
    Applying~\Cref{thm:stability-sample-lower} again gives
    $\stableradius{\alpha}{\cT}\lesssim_\alpha
    (\logstar D)\log\br{\logstar D}$. Combining the two bounds, we get
    \begin{equation}\label{eq:interpolation-small}
        \stableradius{\alpha}{\cE}
        \leq \stableradius{\alpha}{\cC}+\stableradius{\alpha}{\cT}
        \lesssim_\alpha
        \max\bc{\frac{v}{\log v},(\logstar D)\log\br{\logstar D}}.
    \end{equation}

    \noindent\emph{Stable radius of $\cF$.}
    To learn $\cS$, we can run any private learner for $\cF$ on samples
    supported on $Z$ and restrict its output to $Z$. Write
    $K=\stableradius{\alpha}{\cF}$. By Claim~1
    and~\Cref{thm:stability-dimensions}, $K\lesssim_\alpha D$. Applying
    \Cref{thm:stability-sample-upper} with $\delta=D^{-2}$ gives a
    $(1,D^{-2})$-DP, $(\alpha,1/4)$-PAC learner using
    $O_\alpha(K\log D)$ examples. By Lemma~15 of
    \citet{DharangutteSanyal2026}, we can reduce the failure probability
    to $1/10$ while preserving privacy and increasing the sample size
    by only a constant factor.

    Let $n$ be the resulting sample size. Since $n=O_\alpha(D\log D)$,
    we have $D^{-2}\leq 1/(2n^{1.1})$ for sufficiently large $D$.
    The lower bound of \citet{StemmerTsfadia2026} therefore gives
    \[
        D\log D\lesssim n\lesssim_\alpha K\log D,
    \]
    and hence $\stableradius{\alpha}{\cF}\gtrsim_\alpha D$.

    Finally, add the hypotheses in $\cF\setminus\cE$ to $\cE$ one at a
    time. By Claim~1, both dimensions remain unchanged. By
    \Cref{lem:stable-radius-one}, the stable radius stays the same or
    increases by one at each step. Thus, every integer between
    $\stableradius{\alpha}{\cE}$ and $\stableradius{\alpha}{\cF}$ is
    attained. Together with~\eqref{eq:interpolation-small} and the lower
    bound on $\stableradius{\alpha}{\cF}$, this proves the theorem.
\end{proof}

\begin{proof}\textbf{of Claim~1.}
    By Lemma~18 of \citet{DharangutteSanyal2026},
    $\VC\br{\cE}=v$ and $\ldim\br{\cE}=D$. It therefore suffices to show
    that adjoining $\cS$ does not increase either dimension.

    No hypothesis labels points in two different parts of the domain
    positive. Hence every set shattered by $\cF$ lies entirely in $A$,
    $B$ or $Z$. Since each of the three classes contains the zero
    predictor, restricting $\cF$ to any one of these sets gives precisely
    the corresponding class. Thus
    \[
        \VC\br{\cF}
        =\max\bc{\VC\br{\cC},\VC\br{\cT},\VC\br{\cS}}=v.
    \]

    Suppose that $\cF$ shatters a tree of depth $D+1$ and let $x$ be its
    root. The hypotheses labelling $x$ positive must shatter a tree
    of depth $D$. If $x\in A$, there are $2^{v-1}$ such hypotheses.
    If $x\in B$, there are at most $2^D-1$. In either case, there are
    fewer than $2^D$ hypotheses, a contradiction. Finally, if $x\in Z$,
    all these hypotheses belong to $\cS$, whose Littlestone dimension
    is at most $D-1$. Hence $\ldim\br{\cF}=D$.

    The claim follows by monotonicity of both dimensions under inclusion.
\end{proof}

\subsection{Independent class packings}
\label{app:icp-parameters}

\begingroup
\postdisplaypenalty=10000
\begin{proof}\textbf{of~\Cref{cor:icp}.}
    We may assume $K<\infty$ and discard all singleton classes, which
    contribute nothing to the sum. If at most one class remains, the
    claim follows by restriction. Otherwise, varying the hypothesis in
    one class while fixing it in another gives two hypotheses in $\cH$
    that agree at one point and disagree at another.

    In the proof of~\Cref{thm:stability-sample-upper}, run
    \Cref{alg:truncated-exponential} on $100m$ examples. This leaves
    the utility bound unchanged and gives $(0.1,\delta)$-DP since
    $L^2\leq (1+2/99)^2<e^{0.1}$ in the proof
    of~\Cref{lem:truncated-exponential}. Taking
    $\alpha'=\alpha/(1536e)$ as the target error in the final
    application of Lemma~15 of~\citet{DharangutteSanyal2026} gives an
    $(\alpha',1/4)$-PAC learner for $\cH$ with the same privacy
    guarantee using $O_\alpha\br{K\log(K/\delta)}$ examples.

    For $\delta=\alpha/(640n^2)$, it therefore suffices to take
    $n=\Theta_\alpha\br{K\log K}$.

    Let $m_i$ be the sample complexity of $(0.1,10\delta)$-DP,
    $(\alpha,1/4)$-PAC learning of $\cG_i$.
    Restricting the learner for $\cH$ to the domain of $\cG_i$ gives
    $m_i\leq n$, so $10\delta\leq n^{-2}\leq m_i^{-2}$.
    Hence $m_i=\Om{K_i\log K_i}$ by~\Cref{thm:stability-sample-lower}.
    By Theorem~1 of~\citet{DharangutteSanyal2026} with
    $\alpha_0=\alpha$ and $\epsilon=0.1$,
    \[
        K\log K\asymp_\alpha n\gtrsim_\alpha\sum_{i=1}^t m_i
        \gtrsim\sum_{i=1}^t K_i\log K_i.
    \]
\end{proof}
\endgroup

\section{Bounds in terms of the Littlestone dimension}
\label{app:dimension-bounds}

\subsection{Interior point lower bound under deletion}
\label{app:interior-points}

\begin{lemma}[Interior points under deletion]\label{lem:ip}
    Let $k,M\geq 1$, and let $\cM:[M]^k\to[M]$ and $\cM':[M]^{k-1}\to[M]$
    be randomised algorithms satisfying
    \begin{equation}\label{eq:del}
        \Pr\bs{\cM(I)\in E}\leq 2k\Pr\bs{\cM'(I_{-j})\in E}
    \end{equation}
    for all $I\in[M]^k$, $j\in[k]$ and $E\subseteq[M]$, where $I_{-j}$
    omits the $j$th entry of $I$. If $\cM(I)$ is an interior point of $I$
    with probability at least $3/4$ for every $I\in[M]^k$, then
    $\logstar M=\bigO{k}$.
\end{lemma}

\begin{proof}
    We remove the $k$ numbers one at a time, till a single number remains.
    Let $b=4k^2$ and $m,N\geq1$. We say that an algorithm succeeds with probability $p$ if, on
    every input, it returns an interior point of this input with probability
    at least $p$.

    Suppose that
    $\widehat\cM:[b^N]^{m+1}\to[b^N]$ and
    $\widehat\cM':[b^N]^m\to[b^N]$ satisfy~\Cref{eq:del}, and that
    $\widehat\cM$ succeeds with probability $p$. We use them to construct
    $\cM:[N]^m\to[N]$ and $\cM':[N]^{m-1}\to[N]$ such that the two
    algorithms satisfy~\Cref{eq:del} and $\cM$ succeeds with probability
    at least $p-2k/b$.

    Consider the points in $[b^N]$, in increasing lexicographic order, with the strings of $N$ digits in base $b$, in lexicographic order. On input
    $I=(x_1,\ldots,x_m)\in[N]^m$, the algorithm $\cM$ samples $y_0$
    uniformly from these $b^N$ strings. For $i\in[m]$, let $y_i$ agree with
    $y_0$ on the first $x_i$ digits, and let its remaining $N-x_i$ digits be
    independent and uniform in $\bc{0,\ldots,b-1}$.
    Then, $\cM$ runs $\widehat\cM$ on $\widehat I=(y_0,y_1,\ldots,y_m)$ to
    obtain $y$, and returns the length $x$ of the longest prefix of $y$ that
    agrees with $y_0$ (or $1$ if this length is $0$). On input $I_{-j}$, the
    algorithm $\cM'$ omits $y_j$ and does the same with $\widehat\cM'$.
    Averaging~\Cref{eq:del} for $\widehat\cM$ and $\widehat\cM'$ over the
    choice of the strings gives~\Cref{eq:del} for $\cM$ and $\cM'$.

        To bound the success probability of $\cM$, suppose that $y$ is an
    interior point of $\widehat I$, which has probability at least $p$. All
    entries of $\widehat I$ share the first $\min I$ digits of $y_0$, and
    so does $y$, and as a result $x\geq\min I$. Thus, $\cM$ only fails if $x>\max I$,
    which requires that $\max I<N$ and that $y$ agrees with $y_0$ in digit
    $\max I+1$. We show that this event has probability at most $2k/b$, and
    hence $\cM$ succeeds with probability $p-2k/b$.
    Delete $y_0$ from $\widehat I$ and run $\widehat\cM'$ on the
    remaining strings $y_1,\ldots,y_m$. Each $y_i$ copies only the first
    $x_i\leq\max I$ digits of $y_0$. Hence, given $y_1,\ldots,y_m$, digit
    $\max I+1$ of $y_0$ is still uniform in $\bc{0,\ldots,b-1}$, and the
    output of $\widehat\cM'(y_1,\ldots,y_m)$ agrees with $y_0$ in this digit
    with probability $1/b$. By~\Cref{eq:del}, the output of
    $\widehat\cM(\widehat I)$ agrees with probability at most $2k/b$.

    We now consider the algorithms in the lemma. Define $M(1)=b$
    and $M(m+1)=b^{M(m)}$ for $m\geq1$, and suppose that $M\geq M(k)$. We
    restrict the inputs of the algorithms to $[M(k)]$ and round larger
    outputs down to $M(k)$. This preserves~\Cref{eq:del} and keeps interior
    points interior. After applying the above step $k-1$ times, we obtain an
    algorithm $\cM:[b]\to[b]$ and an algorithm $\cM'$ without input which
    satisfy~\Cref{eq:del}, such that $\cM$ succeeds with probability
    \[
        \frac34-(k-1)\frac{2k}{b}=\frac14+\frac{1}{2k}.
    \]
    However, the only interior point of a single number $x$ is $x$ itself.
    For every $x\in[b]$,~\Cref{eq:del} gives
    $\Pr\bs{\cM(x)=x}\leq2k\Pr\bs{\cM'()=x}$. As $\cM'$ has no input,
    averaging over $x$ gives at most $2k/b=1/(2k)$, which is a
    contradiction.

    Thus $M<M(k)$. Finally, as $b\leq M(m)$ and $x\log_2 x\leq 2^x$, we have
    \[
        M(m+1)\leq M(m)^{M(m)}\leq 2^{2^{M(m)}}.
    \]
    Hence, $\logstar M(m)$ increases by at most 2 in each step, which
    yields $\logstar M\leq 2k+\logstar b=\bigO{k}$.
\end{proof}

\subsection{Upper bound on the stable radius}
\label{app:ldim-radius}

We now prove~\Cref{thm:littlestone-upper}, which bounds the \starad from
above in terms of the Littlestone dimension. Recall
from~\Cref{sec:applications-upper} that we draw a pair $(T,h)$ with
probability proportional to its weight, where $T$ is a list of examples
from a dataset $S$ and $h$ is a predictor that is consistent with $T$.
When we delete an example from $T$, we lose $h$ if its pair with the
shorter list $T'$ has weight zero. We need to choose the weights so that
lost predictors account for a small fraction of the total weight.

Note that no predictor is lost if we gave positive weight to every predictor
that is consistent with $T$, as all of them are also consistent with $T'$.
For each list $T$, we
therefore select some of the consistent predictors and give positive
weight to these using the rank and the witness sets
of~\citet{moran2026}. The rank determines the order in which we
select predictors and how much weight they receive. The witness sets
determine which predictors we can leave out, as they are covered by a
selected predictor of higher rank.
For a predictor $h$ and a finite set $A\subseteq\cX$ of points, let
$\cH[h,A]$ be the set of hypotheses in $\cH$ that agree with $h$ on $A$.

\begin{definition}[Rank, {\citet[Definition~1]{moran2026}}]\label{def:rank}
    Let $1\leq D=\ldim\br{\cH}<\infty$, and let $\cU$ be the set of
    predictors $h$ such that $\cH[h,A]$ is nonempty whenever
    $|A|\leq D+1$. Let $F_0=\cU$ and, for $r=1,\ldots,D$, let
    \[
        F_r=\bc{h\in F_{r-1}:\ldim\br{\cH[h,A]}\geq r
            \text{ whenever }|A|\leq D+1-r}.
    \]
    The \emph{rank} of a predictor $h\in\cU$ is
    $\rho(h)=\max\bc{r:h\in F_r}$.
\end{definition}

\noindent The set $\cU$ contains all hypotheses in $\cH$ and all other
predictors that agree with some hypothesis in $\cH$ on any $D+1$ points.
The rank of $h\in\cU$ measures how rich the class $\cH$ remains after we
fix the labels of $h$ on a few points.
We can therefore choose a predictor of high rank when $T$ contains little information and a predictor of low rank is a specific choice,
which we only need once the examples in $T$ rule out the high ranking choices.
The following lemma provides the few points whose labels leave only a class
of Littlestone dimension $\rho(h)$, and which distinguish $h$ from all
other predictors of the same or higher rank.

\begin{lemma}[Witness sets, {\citet[Lemma~6]{moran2026}}]\label{lem:witness}
    For every $h\in\cU$, there is a set $A_h\subseteq\cX$ of at most
    $D-\rho(h)$ points such that $\ldim\br{\cH[h,A_h]}=\rho(h)$, and $h$ is
    the only predictor of rank at least $\rho(h)$ that agrees with $h$ on
    $A_h$.
\end{lemma}

\noindent For every $h\in\cU$, we fix one such set $A_h$ independently of
$T$ and call it the witness set of $h$. If $\rho(h)<D$, such a set exists
as $h\notin F_{\rho(h)+1}$. If $\rho(h)=D$, we can take the empty set.
The witness set of $h$ identifies $h$ among all predictors of at least the
same rank. Every other predictor in $\cU$ that agrees with $h$ on this set
has a strictly lower rank, and we say that $h$ \emph{covers} it. We then use the selection rule in Algorithm~3 of~\citet{moran2026} to
choose predictors for each list $T$. It goes through the predictors in
$\cU$ that are consistent with $T$ in decreasing order of rank, and
selects those that are not covered by a previously selected one. By
construction, every predictor in $\cU$ that is consistent with $T$ is
therefore either selected or covered by a selected predictor of higher
rank. We also require the following guarantee, which bounds the number of
selected predictors in terms of their rank.

\begin{lemma}[{\citet[Lemma~11]{moran2026}}]\label{lem:selected-count}
    For every realisable list $T$ and every $0\leq s\leq D$, at most
    $[2(D+1)]^{D-s}$ of the predictors selected for $T$ have rank $s$.
    Moreover, every $h\in\cU$ of rank $r>s$ covers at most
    $[2(D+1)]^{r-s}$ of them.
\end{lemma}

We use the first bound to control the total weight of the selected predictors, and the second one to control the weight of the lost
predictors.
We now choose the weights of the pairs $(T,h)$ in which $h$ is selected for $T$ and all other pairs have weight zero. The following lemma shows that the predictors
that we lose when we delete an example have small total weight compared
with the predictors selected for the shorter list.

\begin{restatable}{lemma}{rankDeletion}\label{lem:rank-deletion}
    Let $1\leq D=\ldim\br{\cH}<\infty$ and $A\geq 4(D+1)$. There are
    nonnegative weights $w(h)$ and, for every realisable $T$ including the empty
    sample, a finite set $C(T)$ of predictors consistent with $T$ such
    that, for $w(F)=\sum_{h\in F}w(h)$,
    \[
        1\leq w(C(T))\leq 2A^D,\qquad
        w(C(T)\setminus C(T'))\leq \frac{4(D+1)}{A}\,w(C(T'))
    \]
    whenever $T'$ is obtained by deleting one example from $T$.
\end{restatable}
\begin{proof}
    Let $C(T)$ be the set of predictors selected for $T$. We first choose
    the weights. Suppose that we delete an example from $T$ and that a
    predictor is lost, i.e., it lies in $C(T)$ but not in $C(T')$. As it is
    still consistent with $T'$, it is covered by a predictor of higher rank
    in $C(T')$. The lost predictors therefore have small total weight if
    the weight of each predictor is much larger than the total weight of
    the selected predictors that it covers. By~\Cref{lem:selected-count},
    the number of these predictors can grow by a factor of $2(D+1)$ with
    each step down in rank. It is thus sufficient to increase the weight by
    a larger factor with each step up in rank. Let $w(h)=A^{\rho(h)}$ for every $h\in\cU$,
    and $w(h)=0$ otherwise.

    We next bound the weight of the lost predictors. Let
    $u=2(D+1)/A\leq 1/2$, and consider a predictor $h\in C(T')$ of rank
    $r$. By~\Cref{lem:selected-count}, the lost predictors of rank $s<r$
    that it covers have total weight at most
    \[
        [2(D+1)]^{r-s}A^s=u^{r-s}A^r=u^{r-s}\,w(h).
    \]
    Summing over all $s<r$, the lost predictors that $h$ covers have total
    weight at most $w(h)\sum_{j\geq 1}u^j\leq 2u\,w(h)$. As every lost
    predictor is covered by some $h\in C(T')$, summing over all
    $h\in C(T')$ gives
    \[
        w(C(T)\setminus C(T'))\leq 2u\,w(C(T'))
        =\frac{4(D+1)}{A}\,w(C(T')).
    \]

    It remains to bound the total weight of $C(T)$. As $T$ is realisable,
    some hypothesis in $\cH$ is consistent with $T$, so at least one
    predictor is selected. As every selected predictor has weight at least
    one, $w(C(T))\geq 1$. By~\Cref{lem:selected-count}, at most
    $[2(D+1)]^{D-s}$ selected predictors have rank $s$, which gives
    \[
        w(C(T))\leq\sum_{s=0}^D[2(D+1)]^{D-s}A^s
        =A^D\sum_{j=0}^D u^j\leq 2A^D.
    \]
\end{proof}

\medskip
\begin{proof}\textbf{of~\Cref{thm:littlestone-upper}.}
    Take the weights $w$ and the sets $C(T)$ of selected predictors
    from~\Cref{lem:rank-deletion}, and let $\eta=4(D+1)/A$ be the fraction
    of the weight that we lose when we delete an example. We choose $k$,
    $A$ and the maximum length $\ell$ of a list at the end of the proof.
    Fix a realisable dataset $S$ whose size is a multiple of $k$. Consider
    all pairs $(T,h)$ in which $T$ is a list of $t\leq\ell$ draws from $S$
    and $h\in C(T)$ is a selected predictor. We assign each pair the
    weight
    \[
        \br{\frac{1+\alpha/2}{|S|}}^t w(h)
    \]
    and draw $(T,h)$ with probability proportional to its weight. Let $Z$
    be the total weight of all pairs. Recall that $Q_B$ is the
    distribution of $h$ conditional on all draws in $T$ lying in $B$. It
    depends only on $B$, as the weights depend on $S$ only through its
    size, which is determined by $|B|$. As a conditional probability is at
    least the corresponding joint probability, \Cref{eq:common} holds. It
    therefore suffices to show that
    \begin{equation}\label{eq:draws-survive}
        \Pr\bs{\err_S(h)\leq\alpha,\;T\subseteq B_h}\geq\frac1k,
    \end{equation}
    where $B_h$ is a neighbour minimising $Q_B(h)$.
    We first consider what happens when we delete a draw. Fix
    $1\leq i\leq\ell$. For a list $T$ with at least $i$ draws, let $T'$ be
    the list without the $i$th draw. Conversely, we obtain $T$ from $T'$ by
    inserting one of the $|S|$ examples in $S$, which multiplies the weight
    of a pair by $(1+\alpha/2)/|S|$. This gives two bounds.
    \begin{enumerate}[label=(\roman*)]
        \item We say that $h\in C(T)$ is lost if $h\notin C(T')$.
              By~\Cref{lem:rank-deletion}, the lost predictors have total
              weight at most $\eta\,w(C(T'))$ for each insertion. Hence,
              $h$ is lost with probability at most
              $(1+\alpha/2)\eta\leq 2\eta$.
        \item Take any set of pairs $(T',h)$. If we insert only a
              $\gamma$ fraction of the examples in $S$ into each of them,
              the resulting pairs $(T,h)$ have total probability at most
              $(1+\alpha/2)\gamma$ times that of the set.
    \end{enumerate}

    Let $p$ be the probability that $\err_S(h)>\alpha$. The list $T$ is
    empty with probability $w(C(\varnothing))/Z$. Otherwise, delete the
    first draw. By~(i), $h$ is lost with probability at most $2\eta$. If it
    is not lost, $(T',h)$ is also a pair with $\err_S(h)>\alpha$. As $h$ is
    consistent with $T$, it labels the deleted example correctly, which
    holds for less than a $1-\alpha$ fraction of $S$. By~(ii), this case
    has probability at most $(1+\alpha/2)(1-\alpha)p\leq(1-\alpha/2)p$.
    Together, this gives
    \[
        p\leq\frac{w(C(\varnothing))}{Z}+2\eta+\br{1-\frac\alpha2}p,
        \qquad\text{and hence}\qquad
        p\leq\frac2\alpha\br{\frac{w(C(\varnothing))}{Z}+2\eta}.
    \]

    As in the proof of~\Cref{thm:stability-sample-lower}, we now consider
    one draw at a time. For $0\leq i\leq\ell$, let $p_i$ be the probability
    that $h$ is accurate on $S$ and that $B_h$ contains the first $i$ draws
    in $T$, or all draws if there are fewer than $i$. Then $p_0=1-p$, and
    $p_\ell$ is the probability in~\Cref{eq:draws-survive}. The difference
    $p_{i-1}-p_i$ is the probability that $h$ is accurate and that $B_h$
    contains the first $i-1$ draws but not the $i$th draw. Delete the $i$th
    draw. By~(i), $h$ is lost with probability at most $2\eta$. If it is not
    lost, $(T',h)$ is counted in $p_{i-1}$, and the deleted draw lies in
    the $1/k$ fraction of $S$ outside $B_h$. By~(ii), this case has
    probability at most $(1+\alpha/2)p_{i-1}/k\leq(2/k)p_{i-1}$. Together,
    this gives
    \[
        p_{i-1}-p_i\leq\frac2k\,p_{i-1}+2\eta,
        \qquad\text{and hence}\qquad
        p_\ell\geq\br{1-\frac2k}^\ell p_0-2\ell\eta.
    \]

    Finally, let $k=\ceil{4096D/\alpha}$, $\ell=\ceil{64(D/\alpha)\log k}$
    and $A=k^5$. As $4(D+1)\leq k$, we have $\eta\leq k^{-4}$.
    \Cref{lem:rank-deletion} gives $w(C(\varnothing))\leq 2A^D=2k^{5D}$ and
    $w(C(T))\geq 1$ for every list $T$. As $\log(1+\alpha/2)\geq\alpha/3$,
    the lists with $\ell$ draws alone give
    $Z\geq(1+\alpha/2)^\ell\geq k^{21D}$. Therefore,
    \[
        p\leq\frac2\alpha\br{2k^{-16D}+2k^{-4}}\leq\frac14,
    \]
    which gives $p_0\geq 3/4$. Since $\ell\leq(k\log k)/32$, using
    $1-x\geq e^{-2x}$ for $0\leq x\leq 1/2$ gives
    \[
        p_\ell\geq\tfrac34e^{-4\ell/k}-2\ell\eta
        \geq\tfrac34k^{-1/8}-k^{-2}
        \geq\frac1k,
    \]
    which proves~\Cref{eq:draws-survive}. As this holds for every such
    $S$, we have $\nstab{k}{\cH}{\alpha}\leq k$ and hence
    $\stableradius{\alpha}{\cH}\leq k=\bigO{D/\alpha}$.
\end{proof}

\end{document}